\documentclass[a4paper,fleqn]{cas-dc}

\usepackage[numbers]{natbib}
\usepackage{graphicx}
\usepackage{multirow}
\usepackage{array}
\usepackage{adjustbox}
\usepackage{balance}
\usepackage{caption}

\def\tsc#1{\csdef{#1}{\textsc{\lowercase{#1}}\xspace}}
\tsc{WGM}
\tsc{QE}
\tsc{EP}
\tsc{PMS}
\tsc{BEC}
\tsc{DE}

\begin{document}
	\let\WriteBookmarks\relax
	\renewcommand{\floatpagefraction}{0.80}
	\renewcommand{\textfraction}{0.07}
	
	\shorttitle{PAMI-Net for Cross-Subject EEG--Eye Emotion Recognition}
	\shortauthors{Y. Zheng et~al.}
	
	\title[mode=title]{PAMI-Net: Prototype Alignment and Multimodal Interaction for Cross-Subject EEG--Eye Emotion Recognition}
	
	
	\author[aff1]{Yi Zheng}
	\ead{zhengy323@mail2.sysu.edu.cn}
	
	\author[aff1]{Guixing Fu}
	\ead{fugx3@mail2.sysu.edu.cn}
	
	\author[aff1]{Jiaqi Wang}
	\ead{wangjq236@mail2.sysu.edu.cn}
	
	\author[aff2]{Pengbo Qiao}
	\ead{q15525125026@163.com}
	
	\author[aff3]{Lingfei He}
	\ead{lingfei@tju.edu.cn}
	
	\author[aff4]{Jiong Zhang}
	\ead{jiong.zhang@ieee.org}
	
	\author[aff3]{Junhai Xu}
	\cormark[1]
	\ead{jhxu@tju.edu.cn}	
	
	\author[aff1]{Mengting Liu}
	\cormark[1]
	\ead{liumt55@mail.sysu.edu.cn}
	
	
	\cortext[cor1]{Corresponding authors.}
	
	
	\affiliation[aff1]{
		organization={School of Biomedical Engineering, Shenzhen Campus of Sun Yat-sen University},
		city={Shenzhen},
		postcode={518107},
		country={China}
	}
	
	\affiliation[aff2]{
		organization={School of Computing and Artificial Intelligence, Southwest Jiaotong University},
		city={Chengdu},
		postcode={611756},
		country={China}
	}
	
	\affiliation[aff3]{
		organization={School of Computer Science and Technology, Tianjin University},
		city={Tianjin},
		postcode={300354},
		country={China}
	}
	
	\affiliation[aff4]{
		organization={School of Biomedical Engineering, Nanjing University},
		city={Nanjing},
		postcode={215163},
		country={China}
	}

\begin{abstract}
	Electroencephalography (EEG) and eye-tracking signals provide complementary information for emotion recognition. Effective cross-modal feature interaction can further improve recognition performance. However, inter-subject distribution shifts and modality heterogeneity make cross-modal interactions vulnerable to irrelevant feature variations and mismatches in emotional semantics. Existing alignment methods primarily focus on reducing overall inter-subject distribution discrepancies. They often fail to simultaneously preserve the discriminative structure of emotion categories and establish instance-level correspondences between heterogeneous modalities. This limits the effective use of complementary information. Therefore, cross-subject multimodal emotion recognition requires alignment at both the category and instance levels to preserve emotional discriminability and exploit cross-modal complementarity.
	To address these challenges, this paper proposes the Prototype Alignment and Multimodal Interaction Network (PAMI-Net). The network integrates domain-level distribution alignment, class-conditional prototype alignment, and bidirectional cross-modal instance matching based on synchronized EEG--eye pairs. Together, these mechanisms reduce inter-subject distribution discrepancies, preserve the discriminative structure of emotion categories, and establish instance-level correspondences between heterogeneous modalities. A low-rank cross-modal interaction module further captures multiplicative relationships between modalities, enabling efficient fusion of complementary features while retaining modality-specific information. Experiments on the SEED, SEED-IV, and SEED-V datasets demonstrate that PAMI-Net achieves average accuracies of 93.91\%, 89.85\%, and 87.55\%, respectively, under the mixed-session protocol. Under the per-session protocol, PAMI-Net achieves the highest average accuracy in all nine dataset--session combinations. These results demonstrate the effectiveness of the proposed alignment and fusion mechanisms.
\end{abstract}


\maketitle

\section{Introduction}
Emotion recognition aims to infer human emotional states from physiological and behavioral responses. It is an important research topic in affective computing, with broad applications in human-computer interaction, healthcare, and psychological assessment \cite{wang2022systematic,khare2024emotion}. Since emotional states are often reflected in multiple physiological and behavioral signals, multimodal emotion recognition can integrate complementary information from different modalities and capture emotional cues that may not be fully characterized by a single modality \cite{wang2022systematic,dmello2015review}. Among physiological signals, electroencephalography (EEG) directly reflects brain activity and offers high temporal resolution, making it an important modality for emotion recognition \cite{pillalamarri2025review}. In contrast, eye-tracking signals provide behavioral information about visual attention, gaze distribution, and pupillary changes, which also offer valuable cues for emotion recognition \cite{lim2020emotion}. Previous studies have demonstrated that EEG and eye-tracking signals provide complementary emotional information, and their combination can improve emotion recognition performance \cite{lu2015combining,zheng2019emotionmeter}. However, this complementarity does not necessarily translate into reliable recognition performance in cross-subject settings. Different subjects may exhibit substantially different neural and behavioral responses to the same emotional stimuli. Consequently, the same emotion category may exhibit different feature distributions across subjects, resulting in inconsistent emotional representations \cite{ahmad2022survey}. Moreover, EEG and eye-tracking signals differ considerably in their signal sources, feature spaces, and information representations. These differences make it difficult to establish reliable cross-modal correspondences and effectively exploit complementary information \cite{pillalamarri2025review}. Therefore, developing a reliable emotion recognition framework that generalizes to target subjects while effectively exploiting complementary information from heterogeneous modalities remains a key challenge in cross-subject multimodal emotion recognition.

To reduce inter-subject distribution shifts, existing cross-subject studies have primarily adopted domain adaptation methods to learn domain-invariant representations. DANN \cite{ganin2016domain} aligns source and target distributions through adversarial learning. However, its global alignment objective does not explicitly account for emotion category structures, potentially leading to overlapping representations of different categories. MADA \cite{pei2018multi} extends adversarial domain adaptation by introducing multiple category-specific domain discriminators, enabling finer-grained alignment based on category information. However, its alignment is still driven by adversarial domain discrimination, without explicitly constraining the relationships between class prototypes across domains. In particular, it does not directly promote the aggregation of prototypes belonging to the same category across domains or preserve the separation between prototypes of different categories. Although DANN and MADA address inter-subject distribution shifts through global and category-specific adversarial alignment, respectively, neither explicitly optimizes the cross-domain structure of class prototypes. This motivates the incorporation of class-conditional prototype alignment alongside domain-level distribution alignment. Such alignment can reduce inter-subject distribution discrepancies while promoting the aggregation of same-class representations and preserving the discriminative structure of different emotion categories.

However, domain-level distribution alignment and class-level prototype alignment do not necessarily establish reliable instance-level correspondences between heterogeneous modalities. EEG and eye-tracking signals have distinct feature representations. Consequently, unimodal representation learning alone may not establish reliable correspondences between synchronized samples. Previous studies have explored cross-modal matching and contrastive learning to associate EEG and eye-tracking representations \cite{zhu2025multimodal,cheng2026multiview}. However, the instance-pairing information available in unlabeled target domains remains underexploited. Although emotion labels are unavailable in the target domain, synchronized EEG--eye pairs are still available within each domain. These pairs provide instance-level supervision without requiring emotion category labels. Therefore, in addition to domain-level distribution alignment and class-level prototype alignment, the synchronized EEG--eye pairing relationships within both the source and unlabeled target domains can be exploited to establish instance-level cross-modal correspondences. This helps establish more reliable cross-modal representations for subsequent feature interaction despite inter-subject distribution shifts and modality heterogeneity.

Matching synchronized samples is only a first step toward effective multimodal fusion. EEG and eye-tracking signals reflect neural activity and visual behavior, respectively. Their modality-specific representations may contain complementary emotional information that cannot be fully exploited through instance matching alone. Effective multimodal fusion must therefore account for both modality-specific information and interactions between modalities. Traditional feature concatenation relies on subsequent networks to learn cross-modal relationships implicitly. In contrast, tensor fusion explicitly models higher-order interactions between modalities \cite{zadeh2017tensor}. However, full tensor interactions often introduce a large number of parameters and substantial computational overhead. Low-rank multimodal fusion methods \cite{liu2018efficient} offer a more efficient alternative by factorizing modality-specific representations to model multiplicative cross-modal interactions. Recent reviews of EEG-based multimodal emotion recognition have also identified the effective exploitation of complementary information and computational efficiency as important challenges in this field \cite{pillalamarri2025review}. Therefore, an effective fusion strategy should preserve modality-specific representations while explicitly modeling complementary cross-modal interactions with limited computational cost.

The main contributions of this paper are summarized as follows:
\begin{itemize}
	\item We propose a joint alignment strategy that integrates domain-level distribution alignment, class-conditional prototype alignment, and bidirectional cross-modal instance matching. Domain adversarial learning and class-conditional prototype alignment are jointly employed to mitigate potential category overlap caused by global distribution alignment. In addition, synchronized EEG--eye-tracking pairs from both the source and unlabeled target domains are used to establish instance-level correspondences between modalities, providing a reliable representational basis for subsequent complementary feature interaction.
	
	\item We develop a multimodal fusion mechanism based on low-rank multiplicative interactions. Through modality-specific low-rank projections and multiplicative feature interactions, the mechanism explicitly captures complementary relationships between EEG and eye-tracking features. The resulting interaction features are combined with unimodal representations to construct joint emotion representations. This design improves cross-subject emotion recognition while controlling the number of parameters and computational overhead.
	
	\item We conduct systematic experiments on three public datasets, SEED, SEED-IV, and SEED-V, under different cross-subject evaluation protocols. Ablation studies further validate the effectiveness of the proposed method and examine the respective contributions of the alignment mechanisms and complementary feature interactions to cross-subject emotion recognition.
\end{itemize}

\section{RELATED WORK}

\subsection{Cross-Subject Emotion Recognition}

The substantial differences in feature distributions across subjects pose a major challenge to cross-subject emotion recognition, as representations learned from source subjects may not transfer effectively to unseen target subjects. Early studies addressed this issue through statistical distribution alignment. Transfer Component Analysis (TCA) \cite{pan2011domain} learns a common feature subspace to reduce inter-domain distribution discrepancies, while Joint Distribution Adaptation (JDA) \cite{long2013transfer} further aligns both marginal and conditional distributions. With the development of deep learning, domain adaptation methods increasingly adopted adversarial learning. DANN \cite{ganin2016domain} learns domain-invariant features through domain adversarial training, whereas MADA \cite{pei2018multi} introduces multiple category-specific domain discriminators to achieve fine-grained domain adaptation. Subsequent studies have placed greater emphasis on the discriminative structure of cross-domain representations. CAN \cite{kang2019contrastive} jointly optimizes intra-class and inter-class domain differences, while CLISA \cite{shen2023contrastive} constructs contrastive constraints using cross-subject EEG representations associated with the same emotional stimuli to improve feature consistency. Recent work has also explored spatiotemporal representation learning for cross-subject EEG emotion recognition \cite{xiao2026beyond}. With the incorporation of eye-tracking signals into emotion recognition, research has further extended domain adaptation to multimodal settings. For example, CFDA-CSF \cite{jimenez2024cfda} performs cross-domain adaptation in a multimodal feature space and preserves inter-modal correlation information through modality-level statistical constraints. Despite these advances in distribution alignment, category-related discrimination, and cross-subject feature consistency, explicitly preserving cross-domain category prototype structures remains insufficiently explored. In particular, maintaining statistical relationships between modalities does not necessarily ensure consistent representations of the same emotion category across subjects within each modality. This motivates the introduction of explicit class-conditional prototype constraints to promote cross-domain aggregation of same-class representations while maintaining discriminative margins between different categories.

\subsection{Cross-Modal Correspondence Learning}

Cross-modal correspondence learning aims to establish relationships between representations from different modalities, providing a basis for multimodal information integration. Early studies mainly focused on learning shared representations through cross-modal correlation constraints. Deep Canonical Correlation Analysis (DCCA) \cite{andrew2013deep} learns correlated nonlinear representations by maximizing the correlation between different views, while DGCCA-AM \cite{lan2020multimodal} combines generalized canonical correlation analysis with attention mechanisms to strengthen associations among multi-view representations. With the development of contrastive learning, cross-modal learning has increasingly incorporated instance-level correspondence constraints. Contrastive Multiview Coding (CMC) \cite{tian2020contrastive} constructs a contrastive objective based on paired views of the same instance, while ALBEF \cite{li2021align} improves instance-level alignment between visual and textual representations through cross-modal contrastive learning. These methods extend cross-modal representation learning from global correlation modeling to instance-level correspondence learning. However, they primarily focus on establishing relationships between different modalities and do not explicitly address subject-specific distribution shifts in physiological signals.

In physiological signal-based emotion recognition, cross-modal correspondence learning has also been extended to heterogeneous signals such as EEG and eye-tracking. CSMM \cite{zhu2025multimodal} establishes cross-modal matching constraints using paired EEG--eye samples from the source domain, while DA-MCCRL \cite{cheng2026multiview} combines cross-modal contrastive learning with domain adaptation to account for both inter-modal relationships and inter-subject distribution differences. CSMM primarily exploits paired samples from the source domain for cross-modal matching. In unsupervised domain adaptation, although emotion category labels are unavailable in the target domain, synchronized EEG--eye recordings still retain known instance-level correspondences. Therefore, effectively exploiting these target-domain pairing relationships to establish reliable bidirectional cross-modal correspondences, without using target-domain emotion labels, remains an open issue in cross-subject multimodal learning.

\subsection{Cross-Modal Interaction and Fusion}

After establishing cross-modal associations, effectively integrating complementary information from different modalities remains an important issue in multimodal emotion recognition. Traditional feature concatenation and weighted fusion mainly combine features from different modalities, but have limited ability to explicitly model higher-order multiplicative interactions. The Tensor Fusion Network (TFN) \cite{zadeh2017tensor} explicitly models higher-order relationships between modalities through tensor outer products, but full tensor interactions involve a large number of parameters and substantial computational overhead. Low-rank Multimodal Fusion (LMF) \cite{liu2018efficient} reduces the computational complexity of higher-order interactions through low-rank decomposition. Wan et al. \cite{wan2024joint} further combine low-rank tensor fusion with cross-modal attention for joint representation learning of multimodal physiological signals. For multimodal physiological signal fusion, RHPRNet \cite{tang2024hierarchical} combines hierarchical fusion, context adaptation, and contrastive alignment. R2GFANet \cite{shen2026emotion} models modal relationships through region-to-global feature fusion and cross-level spatiotemporal semantic alignment, while Li et al. \cite{li2024incongruity} explore complementary information integration from the perspective of modality inconsistency. These studies have enriched multimodal fusion strategies through higher-order interactions, hierarchical representations, and modal relationship modeling. However, in cross-subject multimodal emotion recognition, fusion performance depends not only on the interaction mechanism but also on the discriminative capability of preceding representations and the quality of cross-modal correspondences. Therefore, effectively modeling higher-order interactions by leveraging reliable cross-modal associations, while preserving modality-specific information and balancing fusion performance with computational overhead, remains an issue worth investigating.

\section{PROPOSED METHOD}

\begin{figure*}[t]
	\centering
	\includegraphics[width=\textwidth]{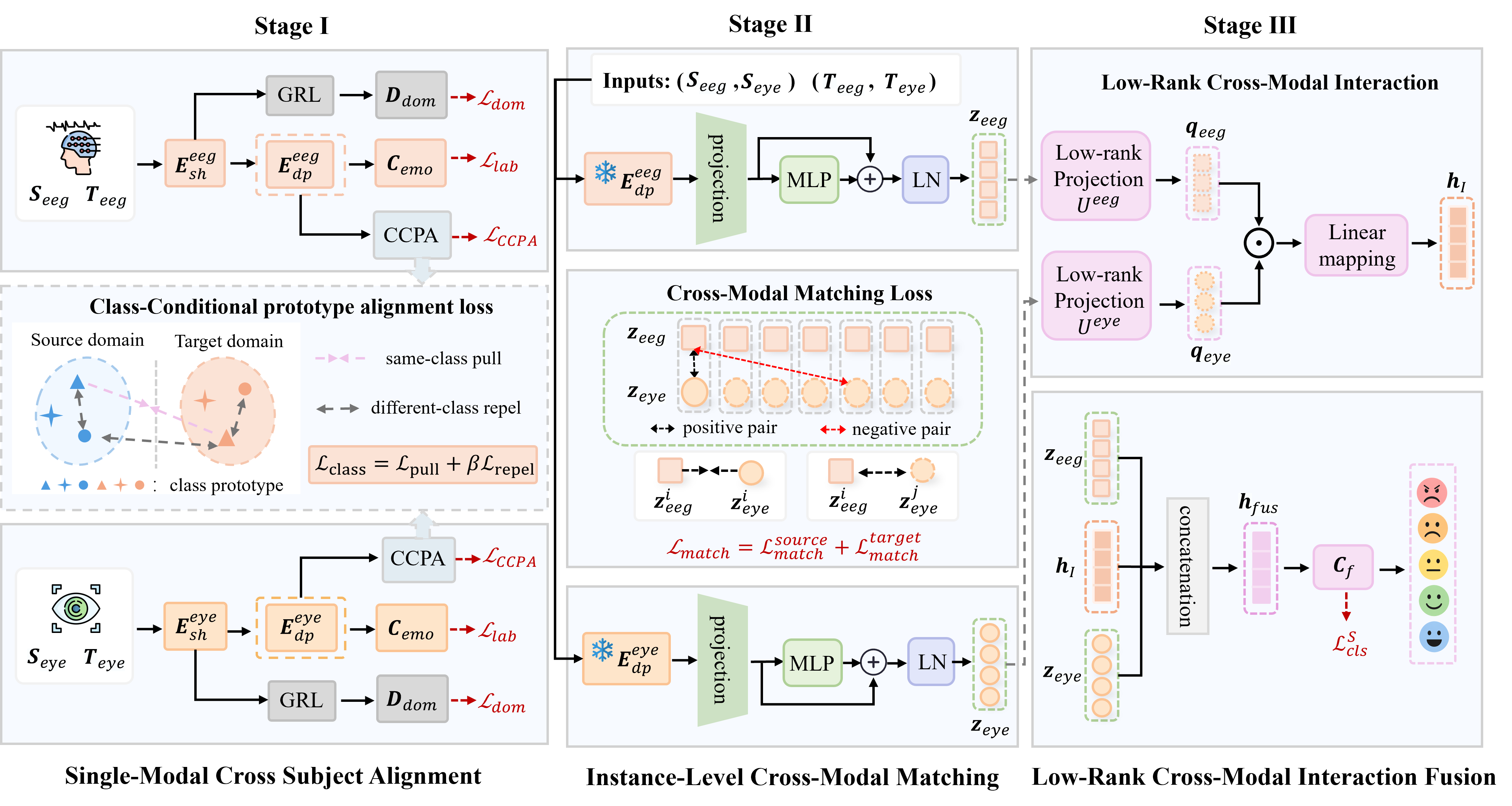}
	\caption{Overall architecture of PAMI-Net. Stage I performs unimodal cross-subject alignment, with the inset illustrating the CCPA constraints. Stage II establishes bidirectional instance-level correspondences using synchronized EEG--eye pairs. Stage III captures low-rank cross-modal interactions and integrates them with modality-specific features. Snowflake symbols indicate frozen pretrained encoders.}
	\label{fig:architecture}
\end{figure*}

The overall architecture of PAMI-Net is illustrated in Fig.~\ref{fig:architecture}. It consists of three stages: unimodal cross-subject alignment, instance-level cross-modal correspondence learning, and low-rank cross-modal interaction. Stage I separately learns cross-subject representations for EEG and eye-tracking features by combining domain adversarial learning with Class-Conditional Prototype Alignment (CCPA), thereby improving the transferability and class discriminability of unimodal representations. Stage II refines modality-specific representations through modality-specific projections and lightweight residual transformations. It then uses synchronized paired samples from the source and unlabeled target domains to establish bidirectional cross-modal matching constraints. Stage III employs Low-Rank Cross-Modal Interaction (LRI) to explicitly model multiplicative interactions between EEG and eye-tracking representations.

\subsection{Problem Definition}

This paper investigates unsupervised domain adaptation for cross-subject EEG--eye-tracking emotion recognition. We adopt a leave-one-subject-out cross-validation strategy, in which the labeled data from the remaining $M_s$ subjects are combined to form the source domain, while the data from the held-out subject serve as the unlabeled target domain, where $M_s$ denotes the number of source-domain subjects.
Let the source-domain dataset be defined as $\mathcal{S} = \left\{ \left(x_{i,s}^{1}, x_{i,s}^{2}, y_{i,s}\right) \right\}_{i=1}^{N_s}$, where $N_s$ denotes the total number of source-domain samples, $x_{i,s}^{1}$ and $x_{i,s}^{2}$ represent the EEG and eye-tracking features of the $i$-th sample, respectively, and $y_{i,s}$ denotes its corresponding emotion category label.
The target-domain dataset is defined as $\mathcal{T} = \left\{ \left(x_{j,t}^{1}, x_{j,t}^{2}\right) \right\}_{j=1}^{N_t}$, where $N_t$ denotes the total number of target-domain samples, and $x_{j,t}^{1}$ and $x_{j,t}^{2}$ represent the paired EEG and eye-tracking features of the $j$-th target-domain sample, respectively. Both domains share the same emotion category space, but individual differences among subjects lead to substantial distribution shifts. Since EEG and eye-tracking signals are synchronously recorded within the same time window, instance-level cross-modal pairing relationships are available in both domains. During training, source-domain emotion labels and cross-modal pairing relationships are accessible, whereas target-domain emotion labels remain unavailable. Under these conditions, the objective is to learn a multimodal emotion classifier $G$ that generalizes across subjects.

\subsection{Single-Modal Cross-Subject Alignment}

\begin{figure*}[t]
	\centering
	\includegraphics[width=\textwidth]{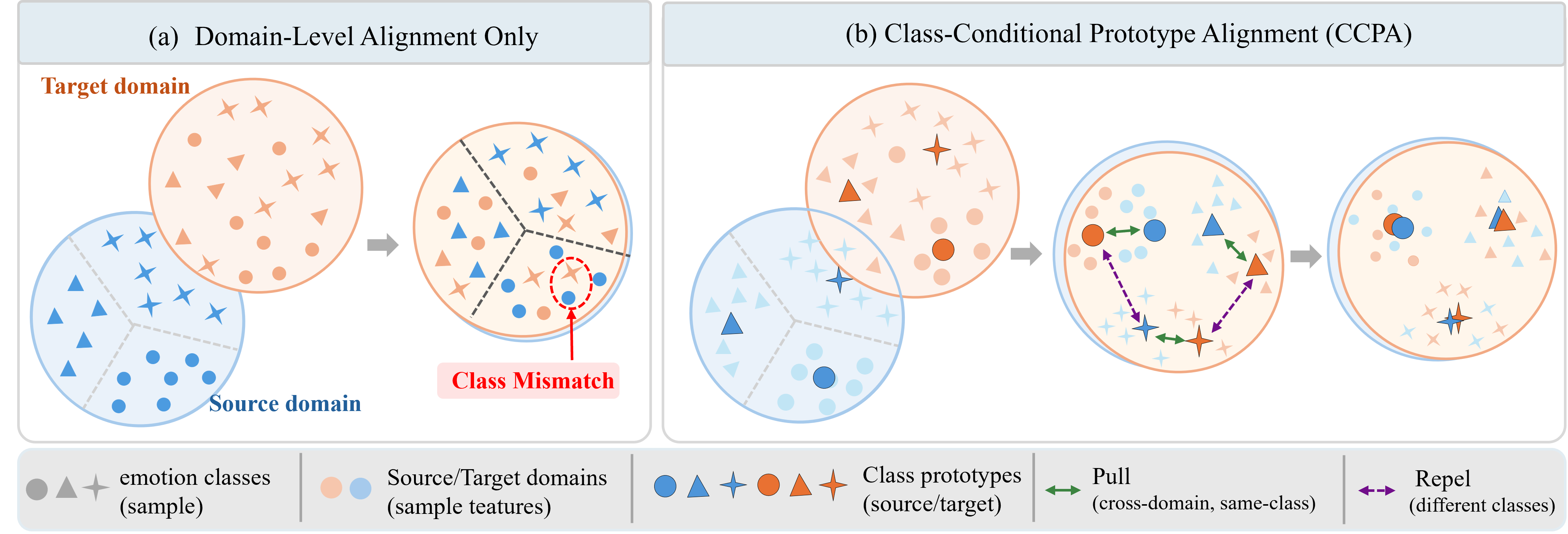}
	\caption{Illustration of class-conditional prototype alignment for cross-subject emotion recognition. (a) Domain-level alignment may lead to overlap or misalignment between different emotion categories. (b) The proposed CCPA aligns same-class prototypes across domains while maintaining separation between different classes.}
	\label{fig:ccpa}
\end{figure*}

EEG and eye-tracking features differ substantially in their feature spaces, while each modality also exhibits considerable inter-subject distribution shifts. Direct cross-modal fusion would therefore require the subsequent network to handle both subject-specific variations and modality heterogeneity. To address this issue, this paper first performs cross-subject alignment separately for each modality, providing stable modality representations for subsequent cross-modal correspondence learning.
Domain adversarial learning reduces the overall distribution discrepancy between the source and target domains. However, as illustrated in Fig.~\ref{fig:ccpa}(a), domain-level alignment alone does not guarantee correct category-level correspondence across domains, as samples from different emotion categories may still overlap or become misaligned even when the overall distributions converge \cite{ganin2016domain}. To address this limitation, we introduce CCPA, as illustrated in Fig.~\ref{fig:ccpa}(b). By bringing same-class prototypes closer across domains while separating those of different classes, CCPA promotes the alignment of same-class representations across subjects while preserving inter-class discriminability.

Let $x_m^i$ denote the input features of the $i$-th sample in modality $m$, where $m \in \{1, 2\}$ represents EEG and eye-tracking, respectively. Considering the differences between shallow and deep features in domain transferability and task discriminability \cite{yosinski2014transferable}, we adopt an architecture combining a shallow encoder $E_{\mathrm{sh}}^m$ and a deep encoder $E_{\mathrm{dp}}^m$. The shallow and deep encoders output representations $h_{\mathrm{sh},i}^m \in \mathbb{R}^{d_s}$ and $h_{\mathrm{dp},i}^m \in \mathbb{R}^{d_p}$, respectively, for domain-level alignment and emotion classification with prototype alignment. Both modalities follow the same training procedure, but their parameters are independent.

For each modality, the Stage I optimization objective consists of three components: source-domain emotion classification, domain adversarial training, and class-conditional prototype alignment. Let the current source-domain batch contain $n_s$ labeled samples and $C$ emotion categories. Denote the ground-truth category indicator of the $i$-th source-domain sample by $y_i^c$, and the probability predicted by the deep classifier for class $c$ by $p_i^c$. The source-domain emotion classification loss is then defined as

\begin{equation}
	\mathcal{L}_{\mathrm{lab}}
	=
	-\frac{1}{n_s}
	\sum_{i=1}^{n_s}
	\sum_{c=1}^{C}
	y_i^c \log p_i^c.
	\label{eq:lab}
\end{equation}

Suppose the current target-domain batch contains $n_t$ unlabeled samples. Let $d_n$ denote the domain label of the $n$-th sample in the combined batch, where 0 and 1 represent the source and target domains, respectively. Let $f_n$ denote the probability assigned to the target domain by the domain predictor. The domain classification loss is then defined as

\begin{equation}
	\mathcal{L}_{\mathrm{dom}}
	=
	-\frac{1}{n_s+n_t}
	\sum_{n=1}^{n_s+n_t}
	\left[
	d_n \log f_n
	+
	(1-d_n)\log(1-f_n)
	\right],
	\label{eq:dom}
\end{equation}
the domain predictor minimizes $\mathcal{L}_{\mathrm{dom}}$ to improve its domain discrimination capability, while the shallow encoder receives reversed gradients through the Gradient Reversal Layer (GRL) \cite{ganin2016domain} to learn domain-invariant representations. This process reduces the overall distribution discrepancy between the two domains, while CCPA further constrains the structure of deep representations at the category level.

Since the target domain has no ground-truth labels, we use the emotion classifier to generate pseudo-labels for target-domain samples and filter them based on confidence scores. This reduces the influence of incorrect pseudo-labels on prototype construction. For each target-domain sample, the predicted class with the highest probability is assigned as its pseudo-label, and the corresponding probability is used as its confidence score. A sample is included in target-domain prototype construction only if its confidence score is greater than or equal to a fixed threshold $\tau$. Based on the ground-truth labels in the source domain and the high-confidence pseudo-labels in the target domain, we construct category prototypes for both domains. Let $\mathcal{I}_c^s$ and $\mathcal{I}_c^t$ denote the sets of sample indices in the current batch that belong to class $c$ in the source domain and are selected as class $c$ in the target domain while satisfying the confidence requirement, respectively. The prototypes of the two domains are defined as

\begin{equation}
	\begin{aligned}
		\mu_c^s
		&=
		\operatorname{Norm}
		\left(
		\frac{1}{|\mathcal{I}_c^s|}
		\sum_{i\in\mathcal{I}_c^s}
		h_{\mathrm{dp},i}^m
		\right),\\
		\mu_c^t
		&=
		\operatorname{Norm}
		\left(
		\frac{
			\sum_{j\in\mathcal{I}_c^t}
			\operatorname{conf}_j h_{\mathrm{dp},j}^m
		}{
			\sum_{j\in\mathcal{I}_c^t}
			\operatorname{conf}_j
		}
		\right),
	\end{aligned}
	\label{eq:prototypes}
\end{equation}
here, $\operatorname{Norm}(\cdot)$ denotes $\ell_2$ normalization. The source-domain prototype is calculated as the mean of samples belonging to the same class, whereas the target-domain prototype is calculated as a confidence-weighted average. If a class has no valid samples in the current batch, its prototype is not constructed.

After obtaining the category prototypes from both domains, we introduce a cross-domain same-class prototype attraction loss, referred to as the pull loss, to encourage alignment between prototypes of the same emotion category across domains. Let $\mathcal{C}^s$ and $\mathcal{C}^t$ denote the sets of classes with valid prototypes in the source and target domains, respectively. The Pull loss encourages similarity between same-class prototypes across domains and is defined as

\begin{equation}
	\mathcal{L}_{\mathrm{pull}}
	=
	-\frac{1}{|\mathcal{C}^s\cap\mathcal{C}^t|}
	\sum_{c\in\mathcal{C}^s\cap\mathcal{C}^t}
	\operatorname{sim}(\mu_c^s,\mu_c^t),
	\label{eq:pull}
\end{equation}
building on the overall distribution alignment achieved through domain adversarial learning, this loss further constrains the cross-domain correspondence between representations of the same emotion category. Meanwhile, to prevent prototypes of different emotion categories from becoming excessively close during alignment, we introduce a cross-class prototype repulsion loss, referred to as the repel loss, to maintain a discriminative margin between different classes. Let $\mathcal{P}^*$ denote the set of all pairs of prototypes belonging to different classes in the combined prototype set. The Repel loss maintains a discriminative margin between different classes and is defined as

\begin{equation}
	\mathcal{L}_{\mathrm{repel}}
	=
	\frac{1}{|\mathcal{P}^*|}
	\sum_{(\mu_a,\mu_b)\in\mathcal{P}^*}
	\max\left(0,\operatorname{sim}(\mu_a,\mu_b)-\delta\right),
	\label{eq:repel}
\end{equation}
where $\delta$ denotes the margin threshold for prototype similarity.

Finally, the pull and repel losses are combined to define the class-conditional prototype alignment loss, which is combined with the source-domain emotion classification loss and the domain adversarial loss to construct the overall optimization objective of Stage I:

\begin{equation}
	\mathcal{L}_{\mathrm{CCPA}}
	=
	\mathcal{L}_{\mathrm{pull}}
	+
	\beta\mathcal{L}_{\mathrm{repel}},
	\label{eq:ccpa-loss}
\end{equation}

\begin{equation}
	\mathcal{L}_{\mathrm{I}}
	=
	\mathcal{L}_{\mathrm{lab}}
	+
	\lambda_d\mathcal{L}_{\mathrm{dom}}
	+
	\mathcal{L}_{\mathrm{CCPA}},
	\label{eq:stage1}
\end{equation}
where $\lambda_d$ and $\beta$ are hyperparameters that control the weights of domain adversarial learning and cross-class prototype repulsion, respectively. If no valid prototype pairs are available in the current batch, the corresponding loss term is set to zero. The above optimization objective is applied independently to the EEG and eye-tracking branches. Each branch learns its own cross-subject representations, providing modality-specific features with strong class discriminability for the cross-modal correspondence learning in Stage II.

\subsection{Instance-Level Cross-Modal Matching}

After Stage I training, the EEG and eye-tracking encoders learn modality-specific representations with cross-subject transferability. However, since the two branches are optimized independently, their outputs have not yet established explicit cross-modal correspondences. Notably, EEG and eye-tracking signals are synchronously recorded under the same stimulus conditions, preserving instance-level pairing relationships between synchronized samples within the same time window. We exploit these relationships to perform cross-modal correspondence learning before the final fusion \cite{li2021align}. Specifically, paired information from both the source domain and the unlabeled target domain is used, without relying on emotion labels from the target domain.

Following the notation in Section~3.2, let $h_{\mathrm{dp},i}^m$ denote the modality features of the $i$-th synchronized sample extracted by the Stage I encoder, where $m \in \{1,2\}$ represents EEG and eye-tracking, respectively. Since the two modalities may have different feature dimensions, we use an independent projection network for each modality to map both feature representations into a common $d_c$-dimensional space. The projected features are then refined by a residual MLP block to obtain the modality representations $z_i^m$. The overall process is defined as

\begin{equation}
	\tilde{z}_i^m
	=
	\operatorname{LN}_{p}^{m}
	\left(
	\operatorname{Dropout}
	\left(
	\operatorname{ReLU}
	\left(
	W_p^m h_{\mathrm{dp},i}^m+b_p^m
	\right)
	\right)
	\right),
	\label{eq:projection}
\end{equation}

\begin{equation}
	z_i^m
	=
	\operatorname{LN}^{m}
	\left(
	\tilde{z}_i^m+\phi^m(\tilde{z}_i^m)
	\right),
	\label{eq:residual}
\end{equation}
where $W_p^m$ and $b_p^m$ are the modality-specific projection parameters. $\phi^m(\cdot)$ denotes the residual refinement network for modality $m$, which consists of two $d_c$-dimensional fully connected layers with ReLU activation and Dropout between them. $\operatorname{LN}_{p}^{m}(\cdot)$ and $\operatorname{LN}^{m}(\cdot)$ denote the corresponding layer normalization operations.

Based on the above modality representations $z_i^1$ and $z_i^2$, we construct a bidirectional cross-modal matching objective using synchronized pairs within each batch. Suppose the current batch contains $B$ synchronized EEG--eye pairs. We define the cross-modal similarity matrix $S\in\mathbb{R}^{B\times B}$ as $S_{ij}=\frac{\operatorname{sim}(z_i^1,z_j^2)}{\tau}$,
where $\operatorname{sim}(\cdot)$ denotes cosine similarity after L2 normalization, and $\tau$ is a temperature parameter. Following the bidirectional matching strategy in paired cross-modal contrastive learning \cite{radford2021learning}, we adopt a bidirectional InfoNCE objective. In the EEG-to-eye direction, the $i$-th EEG representation serves as the query, its synchronized eye-tracking representation is treated as the positive sample, and the remaining eye-tracking representations serve as negative candidates. The corresponding matching loss is defined as

\begin{equation}
	\mathcal{L}_{1\rightarrow 2}
	=
	-\frac{1}{B}
	\sum_{i=1}^{B}
	\log
	\frac{\exp(S_{ii})}
	{\sum_{j=1}^{B}\exp(S_{ij})}.
	\label{eq:matching-12}
\end{equation}

Similarly, in the eye-to-EEG direction, the $j$-th eye-tracking representation serves as the query, and its synchronized EEG representation is treated as the positive sample. The reverse matching loss is defined as

\begin{equation}
	\mathcal{L}_{2\rightarrow 1}
	=
	-\frac{1}{B}
	\sum_{j=1}^{B}
	\log
	\frac{\exp(S_{jj})}
	{\sum_{i=1}^{B}\exp(S_{ij})}.
	\label{eq:matching-21}
\end{equation}

The two losses normalize the similarity matrix along the row and column directions, respectively. We define their average as the symmetric matching loss:
$\mathcal{L}_{\mathrm{match}}=\frac{1}{2}(\mathcal{L}_{1\rightarrow 2}+\mathcal{L}_{2\rightarrow 1})$.
Since the matching objective relies only on synchronized pairing indices and does not require emotion labels, it can be applied to both the labeled source domain and the unlabeled target domain. We construct matching losses for the two domains separately and sum them to obtain the overall matching loss of Stage II:

\begin{equation}
	\mathcal{L}_{\mathrm{match}}^{\mathrm{total}}
	=
	\mathcal{L}_{\mathrm{match}}^{S}
	+
	\mathcal{L}_{\mathrm{match}}^{T},
	\label{eq:matching-total}
\end{equation}
where $\mathcal{L}_{\mathrm{match}}^{S}$ and $\mathcal{L}_{\mathrm{match}}^{T}$ denote the bidirectional cross-modal matching losses for the source and target domains, respectively. After this stage, the two modalities obtain representations with consistent dimensions that are constrained by instance-level correspondences, denoted by $z^1,z^2\in\mathbb{R}^{d_c}$. These representations serve as the inputs to Stage III. The total matching loss and the fusion classification loss jointly optimize Stages II and III.

\subsection{Low-Rank Cross-Modal Interaction Fusion}

After the cross-modal correspondence learning in Stage II, EEG and eye-tracking representations have been mapped into a common feature space, establishing instance-level correspondences between the two modalities. However, these correspondence constraints do not directly capture multiplicative interactions between modalities. Simple feature concatenation also relies primarily on subsequent networks to learn cross-modal relationships implicitly. To address this issue, we introduce LRI, which explicitly models multiplicative relationships between modalities through low-rank factorization. This enables the construction of a joint emotion representation while controlling the number of parameters.

Following the notation in Section~3.3, $z_i^1,z_i^2\in\mathbb{R}^{d_c}$ denote the EEG and eye-tracking representations of the $i$-th sample after Stage II, respectively. We introduce independent low-rank projection matrices for the two modalities to map their representations into an $r$-dimensional interaction space:

\begin{equation}
	q_i^m=U^m z_i^m,\quad m\in\{1,2\},
	\label{eq:low-rank-projection}
\end{equation}
where $U^m\in\mathbb{R}^{r\times d_c}$ denotes the low-rank projection matrix for modality $m$.

The Hadamard product is then applied to construct multiplicative interactions between the two modalities, followed by a linear mapping to generate the cross-modal interaction feature:

\begin{equation}
	h_i=W_l(q_i^1\odot q_i^2)+b_l,
	\label{eq:low-rank-interaction}
\end{equation}
where $\odot$ denotes the Hadamard product, $W_l\in\mathbb{R}^{d_f\times r}$ and $b_l\in\mathbb{R}^{d_f}$ are the parameters of the linear mapping, and $h_i\in\mathbb{R}^{d_f}$ denotes the low-rank interaction representation. This factorized structure avoids explicitly constructing a complete high-dimensional interaction tensor while capturing multiplicative relationships between the two modalities.

To preserve both modality-specific information and cross-modal interactions, we concatenate the EEG representation, eye-tracking representation, and low-rank interaction feature. The resulting feature is fed into the fusion classifier $C_f$ for prediction:

\begin{equation}
	h_{\mathrm{fus},i}=[z_i^1;z_i^2;h_i],
	\qquad
	\hat{\mathbf{y}}_i=
	\operatorname{softmax}(C_f(h_{\mathrm{fus},i})),
	\label{eq:fusion-classification}
\end{equation}
the fusion classifier $C_f$ consists of two fully connected layers, with ReLU activation and Dropout in the hidden layer, and outputs class logits. Supervised training is performed only on labeled source-domain samples. The fusion classification loss is defined as

\begin{equation}
	\mathcal{L}_{\mathrm{cls}}^S
	=
	-\frac{1}{n_s}
	\sum_{i=1}^{n_s}
	\sum_{c=1}^{C}
	y_i^c\log\hat{y}_i^c.
	\label{eq:fusion-classification-loss}
\end{equation}

Stage II and Stage III are jointly optimized, with the overall training objective defined as

\begin{equation}
	\mathcal{L}_{\mathrm{total}}
	=
	\mathcal{L}_{\mathrm{cls}}^S
	+
	\lambda_s\mathcal{L}_{\mathrm{match}}^S
	+
	\lambda_t\mathcal{L}_{\mathrm{match}}^T,
	\label{eq:total-objective}
\end{equation}
where $\lambda_s$ and $\lambda_t$ control the weights of the matching losses in the source and target domains, respectively. The overall framework sequentially performs single-modal cross-subject alignment, instance-level cross-modal correspondence learning, and low-rank interaction fusion, forming a complete process from modality representation learning to emotion classification.

\section{EXPERIMENTS}

This chapter describes the datasets, preprocessing and feature extraction procedures, comparison methods, implementation details, and evaluation protocols used in the experiments.

\subsection{Data Materials}

Our experiments used three publicly available multimodal emotion datasets: SEED~\cite{zheng2015investigating}, SEED-IV~\cite{zheng2019emotionmeter}, and SEED-V~\cite{liu2022comparing}. All three datasets were released by the BCMI Laboratory and contain EEG and eye-tracking recordings collected simultaneously while participants watched emotion-eliciting videos. EEG was recorded using a 62-channel ESI NeuroScan system, while eye-tracking data were acquired simultaneously using SMI equipment. The basic statistics of the three datasets are summarized in Table~\ref{tab:datasets}.

\begin{table}[t]
	\centering
	\caption{Statistics of the SEED, SEED-IV, and SEED-V datasets}
	\label{tab:datasets}
	\begin{tabular}{lccc}
		\hline
		Dataset information & SEED & SEED-IV & SEED-V \\
		\hline
		Num. subjects & 12 & 15 & 16 \\
		Num. sessions & 3 & 3 & 3 \\
		Num. trials & 540 & 1080 & 720 \\
		Num. emotion classes & 3 & 4 & 5 \\
		EEG feature dimension & 310 & 310 & 310 \\
		Eye feature dimension & 33 & 31 & 33 \\
		\hline
	\end{tabular}
\end{table}

SEED includes 12 participants with complete EEG and eye-tracking recordings. Each participant watched 15 emotional videos in each of the three sessions, yielding 540 multimodal trials in total. The dataset covers three emotion categories: negative, neutral, and positive. The three sessions were conducted on different dates to capture changes in participants' states across repeated experiments.

SEED-IV contains multimodal recordings from 15 participants. Each participant completed three sessions, with 24 trials per session (six trials per emotion), yielding 1,080 multimodal trials. The video stimuli elicited four emotions: neutral, sadness, fear, and joy.

SEED-V contains multimodal recordings from 16 participants. Each participant completed three sessions, with 15 trials per session, yielding 720 multimodal trials. The five emotion categories are disgust, fear, sadness, neutral, and joy.

In our experiments, we directly used the preprocessed features officially released with these three datasets. The original EEG signals, recorded at 1,000 Hz, were first filtered using a 0.2--50 Hz bandpass filter. Blink artifacts were then removed using a threshold-based algorithm. Following~\cite{jenke2014feature,duan2013differential}, the EEG signals were downsampled to 200 Hz, and differential entropy (DE) features were extracted from five frequency bands: delta, theta, alpha, beta, and gamma. The extracted features were subsequently smoothed using a linear dynamic system. Each EEG sample contains features from five frequency bands across 62 channels, resulting in a 310-dimensional representation. Eye-tracking features include pupil diameter, fixation, blinking, saccades, and their time- and frequency-domain statistics. The resulting feature dimensions are 33, 31, and 33 for SEED, SEED-IV, and SEED-V, respectively. Both EEG and eye-tracking signals were segmented into non-overlapping 4-s windows. Features from the two modalities within the same window form a synchronized sample pair. Their sample indices were kept consistent during subsequent data partitioning, random shuffling, and batch sampling.

\subsection{Experimental Settings and Comparison Methods}

To systematically evaluate the overall performance of PAMI-Net and the contributions of its key components to cross-subject emotion recognition, we conduct three types of experiments: cross-subject multimodal recognition, cross-subject single-modal recognition, and within-subject multimodal recognition. Cross-subject multimodal recognition serves as the primary evaluation task to assess the generalization capability of the complete framework to unseen subjects. The other two experiments provide supplementary evaluations of cross-subject representation learning and cross-modal information fusion, respectively. We select representative methods for comparison in each experimental setting. For methods with publicly available implementations, we re-evaluate their performance using consistent data splits and evaluation protocols. For methods whose results are taken from previous studies, we retain the results and corresponding evaluation settings reported in the original papers.

\subsubsection{Cross-Subject Multimodal Recognition}

Cross-subject multimodal recognition follows a Leave-One-Subject-Out (LOSO) protocol under an unsupervised domain adaptation setting. In each round, one subject is selected as the target domain, while the remaining subjects constitute the source domain. Existing studies differ in how they organize session data for cross-subject multimodal emotion recognition. To cover representative methods in this field and ensure protocol-appropriate comparisons, we adopt both mixed-session and per-session protocols.
	
Under the mixed-session protocol, data from all three sessions of the target subject are combined to form the target domain, while data from all sessions of the remaining subjects are combined to form the source domain. We consider two categories of comparison methods. The first includes combinations of cross-subject alignment and multimodal fusion methods. Specifically, Source Only, DANN~\cite{ganin2016domain}, and JDA~\cite{long2013transfer} represent cross-subject alignment strategies, while Concatenation, DCCA-AM~\cite{liu2022identifying}, and MDDF~\cite{han2022multimodal} represent multimodal fusion strategies. These baselines are used to evaluate the combined performance of different alignment and fusion approaches. The second category comprises representative cross-subject multimodal emotion recognition methods, including CMSLNet~\cite{chen2025comprehensive}, CiABL~\cite{gong2024ciabl}, CFDA-CSF~\cite{jimenez2024cfda}, CSMM~\cite{zhu2025multimodal}, and R2GFANet~\cite{shen2026emotion}. These methods are used to assess the overall performance of PAMI-Net.

Under the per-session protocol, LOSO experiments are conducted separately for each of the three sessions. In each round, only data from the corresponding session are used to construct the source and target domains. The comparison methods include DCCA~\cite{andrew2013deep}, DANN~\cite{ganin2016domain}, JDA~\cite{long2013transfer}, MWACN~\cite{zhu2022multisource}, RSDA~\cite{gu2020spherical}, CFDA-CSF~\cite{jimenez2024cfda}, and other representative methods with results reported under the same protocol. Among these methods, DANN~\cite{ganin2016domain}, JDA~\cite{long2013transfer}, MWACN~\cite{zhu2022multisource}, and RSDA~\cite{gu2020spherical} perform multimodal adaptation by concatenating synchronized EEG and eye-tracking features.
	
\subsubsection{Cross-Subject Single-Modal Recognition}

To evaluate the category-conditional cross-subject alignment mechanism in Stage I, we conduct a single-modal emotion recognition experiment using EEG as the representative modality, following the LOSO protocol. The model retains the single-modal encoder, emotion classifier, domain discriminator, and category-level prototype alignment mechanism, while excluding the cross-modal matching and fusion modules. The comparison methods include Source Only, DANN~\cite{ganin2016domain}, MADA~\cite{pei2018multi}, JDA~\cite{long2013transfer}, and the self-paced domain adaptation module of CSMM~\cite{zhu2025multimodal} (CSMM-SDAN). These methods represent source-domain supervised learning, global domain adversarial alignment, category-related domain adaptation, joint distribution alignment, and dynamic adversarial domain adaptation, respectively.
	
\subsubsection{Within-Subject Multimodal Recognition}

The within-subject multimodal emotion recognition experiment aims to evaluate the cross-modal correspondence learning and low-rank interaction fusion capabilities of Stage II and Stage III. For SEED, SEED-IV, and SEED-V, the first 9, 14, and 9 trials, respectively, are used for training, while the remaining trials are used for testing. Under this setting, the EEG and eye-tracking encoders are first pre-trained for emotion classification using only the training data from the corresponding subject. The encoder parameters are then fixed, and the cross-modal correspondence learning and fusion classification modules are trained using the deep modality features extracted by these encoders. Since the training and test data come from the same subject, neither cross-subject domain adversarial constraints nor cross-domain category-conditional prototype alignment constraints are introduced. Both cross-modal matching and fusion classification are trained exclusively on synchronized samples from the training set. The comparison methods include Concatenation, DCCA~\cite{andrew2013deep}, DCCA-AM~\cite{liu2022identifying}, MDDF~\cite{han2022multimodal}, and CSMM-Fusion~\cite{zhu2025multimodal}. These methods cover representative strategies, including basic feature concatenation, correlation learning, attention-based fusion, dynamic fusion, and cross-modal contrastive learning.

\subsection{Evaluation Metrics}

We use Accuracy (Acc.), Macro-F1 (F1), and Area Under the ROC Curve (AUC) to evaluate emotion recognition performance. Accuracy serves as the primary evaluation metric and measures the overall classification performance on target subjects. Macro-F1 calculates the F1 score for each emotion category and takes their macro-average to assess recognition performance across different categories. It is defined as

\begin{equation}
	\mathrm{Macro\text{-}F1}
	=
	\frac{1}{C}
	\sum_{c=1}^{C}
	\frac{2\mathrm{Precision}_c\mathrm{Recall}_c}
	{\mathrm{Precision}_c+\mathrm{Recall}_c},
	\label{eq:macro-f1}
\end{equation}
where $C$ denotes the number of emotion categories, and $\mathrm{Precision}_c$ and $\mathrm{Recall}_c$ represent the precision and recall of category $c$, respectively. By assigning equal weights to all categories, Macro-F1 reflects the model's ability to recognize different emotional states in a balanced manner. For multi-class classification, AUC is calculated using the One-vs-Rest (OvR) strategy. Specifically, the area under the ROC curve is calculated separately for each emotion category, and the resulting values are averaged across all categories to evaluate the model's ability to distinguish between different emotion categories.

In the cross-subject recognition experiments, all three metrics are calculated based on the predictions for the target subject in each LOSO round. The mean and standard deviation are then computed across all target subjects.

\subsection{Experimental Setup}

All experiments were implemented using PyTorch. In Stage I, the EEG encoder consists of two shallow fully connected layers and one deep fully connected layer, with 256, 128, and 32 hidden units, respectively. The eye-tracking encoder adopts the same layered structure, with 128, 256, and 128 hidden units, respectively. The networks employ Batch Normalization, ReLU, and Dropout. The output dimensions of the emotion classifier and domain discriminator are $C$ and 2, respectively. The model is trained using the AdamW optimizer, with a batch size of 64, a maximum of 2,000 training epochs, and a weight decay of $1\times10^{-3}$. The initial learning rate and source-domain classification temperature are selected from $\{1\times10^{-4},5\times10^{-4},1\times10^{-3},2\times10^{-3}\}$ and $\{1.0,1.2,1.5,1.8,2.0\}$, respectively. The repulsion loss weight and cosine similarity margin in the category-level prototype constraints are determined based on source-domain validation results. During Stage I training, the domain adversarial weight, category-level alignment weight, and pseudo-label confidence threshold are progressively set to $(0.2,0,0.95)$, $(0.5,0.5,0.90)$, and $(1.0,1.0,0.85)$, respectively, according to the training progress. The gradient reversal coefficient is smoothly increased from 0 to 1 during training.
In Stages II and III, the pre-trained EEG and eye-tracking encoders are frozen, and the common feature dimension for both modalities is set to 128. The Dropout rate of the residual modality self-enhancement module is 0.3, the bidirectional cross-modal matching temperature is 0.1, and the matching loss weights for the source and target domains are both set to 0.1. The rank of the low-rank cross-modal interaction module is set to 32, and the output dimension of the resulting interaction representation is set to $d_f=128$. The hidden layer dimension and Dropout rate of the fusion classifier are set to 256 and 0.3, respectively. Stages II and III are jointly trained using the AdamW optimizer, with an initial learning rate of $1\times10^{-3}$, a batch size of 64, a maximum of 500 training epochs, and a weight decay of $1\times10^{-4}$.

\section{RESULTS AND ANALYSIS}

This section systematically evaluates the emotion recognition performance of PAMI-Net through classification performance comparisons, ablation studies, and feature visualization. It also analyzes the contributions of its key components.

\subsection{Classification Performance}

\begin{figure*}[t]
	\centering
	\includegraphics[width=\textwidth]{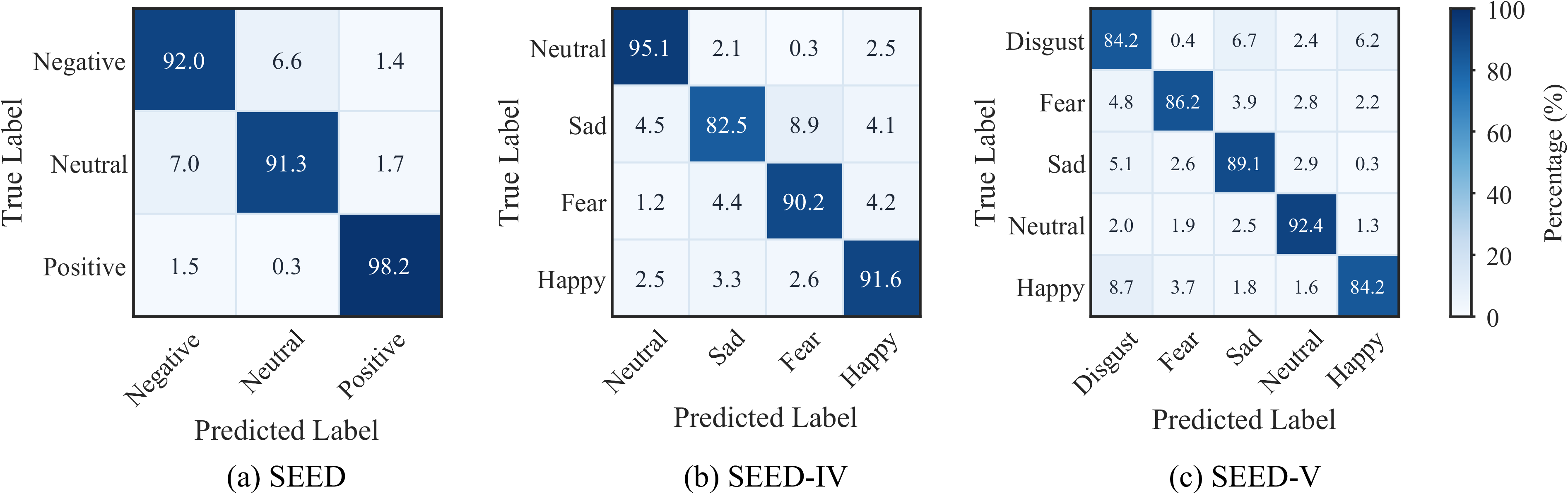}
	\caption{Row-normalized confusion matrices of PAMI-Net on SEED, SEED-IV, and SEED-V under the mixed-session protocol.}
	\label{fig:confusion}
\end{figure*}

Table~\ref{tab:mixed_results} presents the cross-subject multimodal emotion recognition results of different methods under the mixed-session protocol. PAMI-Net achieves average accuracies of 93.91\%, 89.85\%, and 87.55\% on SEED, SEED-IV, and SEED-V, respectively, outperforming all comparison methods on the three datasets. Compared with CSMM, PAMI-Net improves Accuracy by 1.17, 3.61, and 1.63 percentage points, respectively. Notably, on SEED-IV, its Macro-F1 and AUC reach 89.96\% and 92.39\%, respectively, demonstrating balanced recognition and strong category discrimination. PAMI-Net also outperforms direct combinations of cross-subject alignment and multimodal fusion methods. In particular, it achieves a 6.40-percentage-point improvement in Accuracy over DANN + MDDF on SEED-IV. These results highlight the effectiveness of combining category-conditional cross-subject alignment, instance-level cross-modal correspondence learning, and low-rank interaction fusion. Fig.~\ref{fig:confusion} presents the normalized confusion matrices of PAMI-Net on the three datasets. The predictions are concentrated along the main diagonal in all three matrices, indicating that PAMI-Net maintains strong category discrimination across different datasets.

\begin{table*}[t]
	\centering
	\caption{Cross-subject multimodal emotion recognition results under the mixed-session protocol (\%).}
	\label{tab:mixed_results}
	
	\begingroup
	\footnotesize
	\renewcommand{\arraystretch}{1.30}
	\setlength{\extrarowheight}{0.5pt}
	\setlength{\tabcolsep}{2pt}
	
	\begin{adjustbox}{max width=\textwidth}
		\begin{tabular}{
				@{}
				>{\centering\arraybackslash}m{1.55cm}
				@{\hspace{4pt}}
				>{\centering\arraybackslash}m{2.00cm}
				@{\hspace{4pt}}|
				*{3}{>{\centering\arraybackslash\scriptsize}m{1.43cm}}
				|*{3}{>{\centering\arraybackslash\scriptsize}m{1.43cm}}
				|*{3}{>{\centering\arraybackslash\scriptsize}m{1.43cm}}
				@{}
			}
			\hline
			
			\multirow{2}{*}{\shortstack{Cross-subject\\alignment}} &
			\multirow{2}{*}{\shortstack{Multi-modal\\fusion}} &
			\multicolumn{3}{c|}{SEED} &
			\multicolumn{3}{c|}{SEED-IV} &
			\multicolumn{3}{c}{SEED-V} \\
			
			\cline{3-11}
			& & Acc & F1 & AUC & Acc & F1 & AUC & Acc & F1 & AUC \\
			\hline
			
			\multirow[c]{3}{*}{Source Only$^\dagger$}
			& Concatenation
			& $72.33 \pm 6.69$
			& $72.26 \pm 6.78$
			& $76.88 \pm 3.67$
			& $65.45 \pm 5.15$
			& $65.32 \pm 5.12$
			& $65.03 \pm 2.46$
			& $66.99 \pm 8.40$
			& $66.75 \pm 8.40$
			& $76.18 \pm 3.57$ \\
			
			& DCCA-AM
			& $83.43 \pm 4.87$
			& $80.35 \pm 5.02$
			& $87.68 \pm 3.00$
			& $76.17 \pm 5.82$
			& $78.11 \pm 5.71$
			& $75.45 \pm 2.49$
			& $78.03 \pm 11.59$
			& $77.29 \pm 12.01$
			& $80.15 \pm 6.27$ \\
			
			& MDDF
			& $87.88 \pm 8.75$
			& $76.58 \pm 4.37$
			& $90.86 \pm 6.60$
			& $78.44 \pm 10.66$
			& $79.33 \pm 11.31$
			& $85.14 \pm 7.26$
			& $78.93 \pm 13.83$
			& $79.72 \pm 15.74$
			& $86.41 \pm 8.94$ \\
			
			\hline
			
			\multirow[c]{3}{*}{DANN$^\dagger$}
			& Concatenation
			& $84.82 \pm 9.73$
			& $86.50 \pm 10.03$
			& $88.76 \pm 4.01$
			& $79.23 \pm 9.04$
			& $78.94 \pm 9.09$
			& $82.76 \pm 4.15$
			& $72.82 \pm 10.39$
			& $72.35 \pm 11.01$
			& $80.58 \pm 5.02$ \\
			
			& DCCA-AM
			& $87.69 \pm 8.36$
			& $87.45 \pm 8.57$
			& \mbox{\textbf{95.46 $\pm$ 4.57}}
			& $79.89 \pm 8.26$
			& $79.52 \pm 8.24$
			& $84.61 \pm 4.46$
			& $77.64 \pm 10.76$
			& $77.14 \pm 11.00$
			& $89.60 \pm 6.72$ \\
			
			& MDDF
			& $90.92 \pm 8.22$
			& $91.30 \pm 8.11$
			& $93.18 \pm 6.14$
			& $83.45 \pm 7.06$
			& $84.04 \pm 6.65$
			& $88.11 \pm 5.04$
			& $86.75 \pm 9.98$
			& \mbox{\textbf{87.56 $\pm$ 9.48}}
			& $91.15 \pm 6.66$ \\
			
			\hline
			
			\multirow[c]{3}{*}{JDA$^\dagger$}
			& Concatenation
			& $82.10 \pm 6.84$
			& $81.90 \pm 6.84$
			& $88.00 \pm 4.34$
			& $77.01 \pm 9.88$
			& $76.47 \pm 10.18$
			& $82.61 \pm 4.96$
			& $74.23 \pm 12.67$
			& $73.34 \pm 13.18$
			& $82.19 \pm 7.00$ \\
			
			& DCCA-AM
			& $80.93 \pm 5.70$
			& $80.64 \pm 5.84$
			& $92.69 \pm 3.47$
			& $77.03 \pm 8.56$
			& $76.82 \pm 8.48$
			& $82.21 \pm 4.76$
			& $70.80 \pm 12.22$
			& $69.99 \pm 12.34$
			& $81.72 \pm 6.43$ \\
			
			& MDDF
			& $81.68 \pm 4.90$
			& $81.34 \pm 4.99$
			& $82.65 \pm 3.46$
			& $74.54 \pm 8.36$
			& $73.95 \pm 8.25$
			& $81.50 \pm 4.76$
			& $69.52 \pm 12.89$
			& $68.56 \pm 12.90$
			& $80.28 \pm 7.83$ \\
			
			\hline
			
			\multicolumn{2}{c|}{CMSLNet}
			& --
			& --
			& --
			& $83.15 \pm 9.84$
			& --
			& --
			& $87.32 \pm 14.81$
			& --
			& -- \\
			
			\hline
			
			\multicolumn{2}{c|}{CiABL}
			& $64.79 \pm 12.86$
			& $66.81 \pm 12.22$
			& $75.03 \pm 10.88$
			& $61.00 \pm 12.84$
			& $61.39 \pm 13.35$
			& $74.02 \pm 8.72$
			& $73.19 \pm 7.55$
			& $74.34 \pm 8.13$
			& $83.40 \pm 4.70$ \\
			
			\hline
			
			\multicolumn{2}{c|}{CFDA-CSF$^\dagger$}
			& $90.04 \pm 5.46$
			& --
			& --
			& \underline{$89.60 \pm 6.65$}
			& --
			& --
			& $80.01 \pm 11.30$
			& --
			& -- \\
			
			\hline
			
			\multicolumn{2}{c|}{CSMM$^\dagger$}
			& \underline{$92.74 \pm 4.21$}
			& $92.80 \pm 4.22$
			& $94.52 \pm 3.18$
			& $86.24 \pm 6.11$
			& $86.43 \pm 5.95$
			& $90.89 \pm 4.04$
			& \underline{$85.92 \pm 10.70$}
			& $86.27 \pm 11.55$
			& $90.15 \pm 6.43$ \\
			
			\hline
			
			\multicolumn{2}{c|}{R2GFANet}
			& --
			& --
			& --
			& $81.30 \pm 7.06$
			& --
			& --
			& $78.89 \pm 10.45$
			& --
			& -- \\
			
			\hline
			
			\multicolumn{2}{c|}{PAMI-Net}
			& \mbox{\textbf{93.91 $\pm$ 5.27}}
			& \mbox{\textbf{93.90 $\pm$ 5.37}}
			& 95.34 $\pm$ 3.94
			& \mbox{\textbf{89.85 $\pm$ 6.55}}
			& \mbox{\textbf{89.96 $\pm$ 6.45}}
			& \mbox{\textbf{92.39 $\pm$ 4.35}}
			& \mbox{\textbf{87.55 $\pm$ 9.53}}
			& 87.44 $\pm$ 9.85
			& \mbox{\textbf{92.06 $\pm$ 6.11}} \\
			
			\hline
		\end{tabular}
	\end{adjustbox}
	
	\endgroup
	
	\vspace{2pt}
	\begin{minipage}{\textwidth}
		\footnotesize
		The best and second-best results under the same evaluation protocol are highlighted in bold and underlined, respectively. ``--'' indicates unavailable results. $\dagger$ indicates results re-evaluated under our experimental protocol; unmarked baseline results are taken from the corresponding original publications.
	\end{minipage}
	
\end{table*}

To further evaluate recognition performance under different session organization schemes, Table~\ref{tab:persession_results} compares different methods under the per-session protocol. PAMI-Net achieves the highest average accuracy across all nine dataset--session combinations. The session-wise averages for SEED, SEED-IV, and SEED-V are 94.76\%, 93.13\%, and 92.04\%, respectively. Together with the mixed-session results, these findings demonstrate the consistent recognition performance of PAMI-Net under both cross-subject evaluation protocols.

\begin{table*}[t]
	\centering
	\caption{Cross-subject multimodal emotion recognition accuracy under the per-session protocol (\%).}
	\label{tab:persession_results}
	
	\begingroup
	\small
	\renewcommand{\arraystretch}{1.4}
	\setlength{\extrarowheight}{1.5pt}
	\setlength{\tabcolsep}{3.5pt}
	
	\begin{adjustbox}{max width=\textwidth}
		\begin{tabular}{c|ccc|ccc|ccc}
			\hline
			\multirow{2}{*}{Method} &
			\multicolumn{3}{c|}{SEED} &
			\multicolumn{3}{c|}{SEED-IV} &
			\multicolumn{3}{c}{SEED-V} \\
			\cline{2-10}
			& SESSION 1 & SESSION 2 & SESSION 3
			& SESSION 1 & SESSION 2 & SESSION 3
			& SESSION 1 & SESSION 2 & SESSION 3 \\
			\hline
			
			DCCA$^\dagger$
			& 87.63 $\pm$ 9.68 & 80.48 $\pm$ 12.54 & 90.22 $\pm$ 6.62
			& 54.71 $\pm$ 11.34 & 64.17 $\pm$ 10.09 & 63.80 $\pm$ 11.29
			& 49.88 $\pm$ 8.57 & 52.18 $\pm$ 17.18 & 52.64 $\pm$ 18.57 \\
			
			DANN$^\dagger$
			& 87.11 $\pm$ 7.76 & 81.66 $\pm$ 15.06 & 88.37 $\pm$ 10.44
			& 76.43 $\pm$ 11.29 & 82.51 $\pm$ 9.12 & 79.45 $\pm$ 9.18
			& 74.10 $\pm$ 14.45 & 81.80 $\pm$ 16.84 & 80.68 $\pm$ 16.83 \\
			
			JDA$^\dagger$
			& 87.03 $\pm$ 6.88 & 85.02 $\pm$ 11.97 & 87.56 $\pm$ 8.48
			& 66.53 $\pm$ 10.05 & 81.83 $\pm$ 9.17 & 79.73 $\pm$ 9.13
			& 73.88 $\pm$ 15.73 & 82.23 $\pm$ 14.79 & 81.94 $\pm$ 18.51 \\
			
			MWACN
			& 89.67 $\pm$ 8.55 & 83.71 $\pm$ 18.05 & 89.13 $\pm$ 9.29
			& 72.38 $\pm$ 9.76 & 76.61 $\pm$ 7.96 & 72.67 $\pm$ 12.37
			& 75.82 $\pm$ 16.79 & 84.10 $\pm$ 15.78 & 85.59 $\pm$ 16.13 \\
			
			RSDA
			& 84.76 $\pm$ 11.80 & 83.48 $\pm$ 13.43 & 89.74 $\pm$ 11.09
			& 73.76 $\pm$ 10.02 & 81.73 $\pm$ 9.83 & 75.78 $\pm$ 10.79
			& 78.09 $\pm$ 12.92 & 81.21 $\pm$ 15.01 & 86.21 $\pm$ 17.52 \\
			
			CFDA-CSF$^\dagger$
			& \underline{93.05 $\pm$ 6.22}
			& 85.87 $\pm$ 13.52
			& 91.20 $\pm$ 8.39
			& \underline{85.72 $\pm$ 11.02}
			& 89.60 $\pm$ 6.65
			& 86.88 $\pm$ 10.79
			& \underline{88.49 $\pm$ 12.32}
			& \underline{91.37 $\pm$ 12.92}
			& \underline{91.57 $\pm$ 15.49} \\
			
			CSMM$^\dagger$
			& 93.01 $\pm$ 6.22
			& \underline{91.89 $\pm$ 6.55}
			& \underline{93.86 $\pm$ 5.96}
			& 85.45 $\pm$ 7.54
			& \underline{93.03 $\pm$ 5.66}
			& \underline{92.21 $\pm$ 8.94}
			& 86.42 $\pm$ 8.94
			& 85.88 $\pm$ 9.48
			& 91.31 $\pm$ 5.79 \\
			
			\hline
			PAMI-Net
			& \textbf{95.72 $\pm$ 5.65}
			& \textbf{91.91 $\pm$ 10.80}
			& \textbf{96.64 $\pm$ 3.92}
			& \textbf{92.79 $\pm$ 6.75}
			& \textbf{94.15 $\pm$ 4.91}
			& \textbf{92.44 $\pm$ 8.83}
			& \textbf{91.77 $\pm$ 9.18}
			& \textbf{91.61 $\pm$ 9.33}
			& \textbf{92.75 $\pm$ 8.63} \\
			\hline
		\end{tabular}
	\end{adjustbox}
	
	\endgroup
	
	\vspace{2pt}
	\begin{minipage}{\textwidth}
		\footnotesize
		The best and second-best results under the same evaluation protocol are highlighted in bold and underlined, respectively. $\dagger$ indicates results re-evaluated under our experimental protocol; unmarked baseline results are taken from the corresponding original publications.
	\end{minipage}
	
\end{table*}

In addition to evaluating the complete model in cross-subject multimodal recognition, Tables~\ref{tab:single_results} and~\ref{tab:within_results} assess the contributions of different components of PAMI-Net through cross-subject single-modal adaptation and within-subject multimodal recognition, respectively. For cross-subject EEG recognition, Stage I achieves accuracies of 91.42\%, 88.58\%, and 86.49\% on SEED, SEED-IV, and SEED-V, respectively, outperforming all corresponding comparison methods. These results demonstrate the contribution of category-conditional prototype alignment to discriminative representation learning across subjects. For within-subject multimodal recognition, the Stage II--III model achieves accuracies of 92.02\%, 88.15\%, and 82.76\% on the three datasets, respectively, and obtains the highest AUC on all three datasets. These results demonstrate that combining instance-level cross-modal correspondence learning with low-rank interaction fusion effectively exploits complementary emotional information from EEG and eye-tracking signals.

\begin{table*}[t]
	\centering
	\caption{Cross-subject emotion recognition results using EEG only (\%).}
	\label{tab:single_results}
	
	\begingroup
	\small
	\renewcommand{\arraystretch}{1.15}
	\setlength{\extrarowheight}{0.5pt}
	\setlength{\tabcolsep}{3.5pt}
	
	\begin{adjustbox}{max width=\textwidth}
		\begin{tabular}{c|ccc|ccc|ccc}
			\hline
			\multirow{2}{*}{Method} &
			\multicolumn{3}{c|}{SEED} &
			\multicolumn{3}{c|}{SEED-IV} &
			\multicolumn{3}{c}{SEED-V} \\
			\cline{2-10}
			& Acc & F1 & AUC & Acc & F1 & AUC & Acc & F1 & AUC \\
			\hline
			
			Source Only$^\dagger$
			& 67.63 $\pm$ 10.09 & 67.74 $\pm$ 9.69 & 75.67 $\pm$ 7.55
			& 64.36 $\pm$ 12.37 & 56.34 $\pm$ 6.42 & 75.89 $\pm$ 8.23
			& 60.98 $\pm$ 13.21 & 60.16 $\pm$ 15.16 & 75.48 $\pm$ 8.48 \\
			
			DANN$^\dagger$
			& 88.23 $\pm$ 7.97 & 88.59 $\pm$ 7.85 & 91.13 $\pm$ 5.99
			& 84.24 $\pm$ 7.44 & 84.63 $\pm$ 6.98 & 89.13 $\pm$ 5.05
			& 85.90 $\pm$ 10.42 & 86.61 $\pm$ 10.03 & 90.86 $\pm$ 6.42 \\
			
			MADA$^\dagger$
			& 83.32 $\pm$ 8.59 & 84.00 $\pm$ 9.07 & 87.42 $\pm$ 6.49
			& 72.34 $\pm$ 9.11 & 73.51 $\pm$ 8.78 & 81.15 $\pm$ 5.66
			& 75.26 $\pm$ 9.81 & 73.92 $\pm$ 11.50 & 83.69 $\pm$ 6.29 \\
			
			JDA$^\dagger$
			& 74.75 $\pm$ 8.20 & 74.27 $\pm$ 8.12 & 88.87 $\pm$ 5.85
			& 68.97 $\pm$ 13.46 & 68.79 $\pm$ 13.48 & 89.92 $\pm$ 8.74
			& 64.48 $\pm$ 11.85 & 64.51 $\pm$ 11.87 & 81.70 $\pm$ 9.46 \\
			
			CSMM-SDAN$^\dagger$
			& 89.15 $\pm$ 12.47 & 88.95 $\pm$ 12.60 & 93.81 $\pm$ 10.28
			& 83.43 $\pm$ 10.42 & 81.95 $\pm$ 10.98 & 93.62 $\pm$ 9.15
			& 84.29 $\pm$ 11.51 & 86.75 $\pm$ 12.24 & 91.16 $\pm$ 6.14 \\
			
			\hline
			Ours
			& 91.42 $\pm$ 7.98 & 91.11 $\pm$ 8.10 & 94.12 $\pm$ 4.45
			& 88.58 $\pm$ 8.51 & 88.28 $\pm$ 8.62 & 96.54 $\pm$ 6.04
			& 86.49 $\pm$ 14.59 & 87.35 $\pm$ 14.52 & 92.64 $\pm$ 11.39 \\
			\hline
		\end{tabular}
	\end{adjustbox}
	
	\endgroup
\end{table*}

\begin{table*}[t]
	\centering
	\caption{Intra-subject multimodal emotion recognition results (\%).}
	\label{tab:within_results}
	
	\begingroup
	\small
	\renewcommand{\arraystretch}{1.15}
\setlength{\extrarowheight}{0.5pt}
	\setlength{\tabcolsep}{3.5pt}
	
	\begin{adjustbox}{max width=\textwidth}
		\begin{tabular}{c|ccc|ccc|ccc}
			\hline
			\multirow{2}{*}{Method} &
			\multicolumn{3}{c|}{SEED} &
			\multicolumn{3}{c|}{SEED-IV} &
			\multicolumn{3}{c}{SEED-V} \\
			\cline{2-10}
			& Acc & F1 & AUC & Acc & F1 & AUC & Acc & F1 & AUC \\
			\hline
			
			Concatenation$^\dagger$
			& 72.89 $\pm$ 8.64 & 70.78 $\pm$ 10.15 & 76.82 $\pm$ 6.65
			& 70.79 $\pm$ 8.37 & 70.02 $\pm$ 8.42 & 75.63 $\pm$ 5.44
			& 54.38 $\pm$ 9.04 & 52.73 $\pm$ 9.01 & 63.06 $\pm$ 5.48 \\
			
			DCCA$^\dagger$
			& 75.36 $\pm$ 9.85 & 78.38 $\pm$ 8.87 & 81.01 $\pm$ 7.51
			& 72.89 $\pm$ 13.33 & 73.85 $\pm$ 10.11 & 81.75 $\pm$ 9.23
			& 59.99 $\pm$ 10.51 & 53.32 $\pm$ 14.60 & 73.75 $\pm$ 7.43 \\
			
			DCCA-AM$^\dagger$
			& 90.27 $\pm$ 9.02 & 91.18 $\pm$ 10.53 & 92.54 $\pm$ 6.91
			& 83.12 $\pm$ 9.36 & 83.93 $\pm$ 12.20 & 89.82 $\pm$ 5.95
			& 73.34 $\pm$ 12.38 & 70.30 $\pm$ 17.00 & 83.67 $\pm$ 8.68 \\
			
			MDDF$^\dagger$
			& 90.43 $\pm$ 10.28 & 91.35 $\pm$ 9.84 & 92.61 $\pm$ 7.96
			& 84.02 $\pm$ 11.95 & 83.11 $\pm$ 15.46 & 89.89 $\pm$ 8.02
			& 70.89 $\pm$ 13.33 & 71.81 $\pm$ 13.69 & 84.64 $\pm$ 6.88 \\
			
			CSMM-Fusion$^\dagger$
			& 91.36 $\pm$ 7.73 & 92.25 $\pm$ 6.81 & 93.10 $\pm$ 6.16
			& 87.56 $\pm$ 11.54 & 87.63 $\pm$ 10.15 & 91.96 $\pm$ 6.31
			& 80.10 $\pm$ 11.34 & 76.89 $\pm$ 14.12 & 87.84 $\pm$ 7.02 \\
			
			\hline
			Ours
			& 92.02 $\pm$ 7.24 & 92.81 $\pm$ 8.73 & 94.77 $\pm$ 5.62
			& 88.15 $\pm$ 6.21 & 88.40 $\pm$ 10.43 & 92.92 $\pm$ 6.77
			& 82.76 $\pm$ 6.94 & 77.88 $\pm$ 8.84 & 90.58 $\pm$ 4.34 \\
			\hline
		\end{tabular}
	\end{adjustbox}
	
	\endgroup
\end{table*}

\subsection{Ablation Study}


\subsubsection{Overall Component Ablation}

Table~\ref{tab:ablation_components} reports the ablation results for different combinations of the four components. For each configuration, the EEG and eye-tracking encoders are trained from initialization under the corresponding Stage I setting and frozen during subsequent Stage II/III training. The modality-specific projection layers and MLP-based residual self-enhancement modules are also trained in Stage II/III and retained across configurations. Both domain-level alignment and category-conditional prototype alignment improve recognition performance, with their contributions remaining consistent across configurations with and without LRI. These results indicate that the two alignment mechanisms enhance cross-subject representations from the perspectives of overall distribution consistency and category-level discriminative structure, respectively. The introduction of instance-level cross-modal matching further increases Accuracy by 5.26, 6.99, and 8.65 percentage points on SEED, SEED-IV, and SEED-V, respectively, demonstrating the value of synchronized paired samples for learning cross-modal correspondences. In contrast, LRI does not yield consistent performance gains without instance-level matching. However, when combined with domain-level alignment, category-conditional prototype alignment, and instance-level matching, it further improves Accuracy by 1.77, 3.47, and 1.09 percentage points, respectively. This suggests that multiplicative interactions benefit from reliable semantic correspondences between modalities. By establishing instance-level correspondences between EEG and eye-tracking features, cross-modal matching helps reduce ineffective interactions caused by semantic inconsistencies, allowing LRI to better capture complementary information across modalities. The complete PAMI-Net achieves the highest Accuracy on all three datasets, demonstrating the effectiveness of jointly modeling cross-subject alignment, instance-level cross-modal correspondence, and low-rank interaction.

\begin{table}[t]
	\centering
	\caption{Ablation results of core module combinations under the mixed-session protocol (\%).}
	\label{tab:ablation_components}
	
	\begingroup
	\footnotesize
	\renewcommand{\arraystretch}{1.2}
	\setlength{\tabcolsep}{2pt}
	\setlength{\extrarowheight}{0.5pt}
	
	\begin{tabular}{@{}lccccccc@{}}
		\hline
		Variant & D & C & I & L
		& SEED Acc & SEED-IV Acc & SEED-V Acc \\
		\hline
		
		Baseline
		& $\times$ & $\times$ & $\times$ & $\times$
		& $84.41 \pm 8.15$
		& $74.30 \pm 9.81$
		& $71.11 \pm 13.79$ \\
		
		Domain
		& $\checkmark$ & $\times$ & $\times$ & $\times$
		& $85.62 \pm 8.16$
		& $78.51 \pm 11.46$
		& $74.24 \pm 14.65$ \\
		
		Domain+C
		& $\checkmark$ & $\checkmark$ & $\times$ & $\times$
		& $86.88 \pm 8.36$
		& $79.39 \pm 10.84$
		& $77.81 \pm 17.10$ \\
		
		Domain+C+I
		& $\checkmark$ & $\checkmark$ & $\checkmark$ & $\times$
		& $92.14 \pm 5.88$
		& $86.38 \pm 7.54$
		& $86.46 \pm 11.71$ \\
		
		LRI only
		& $\times$ & $\times$ & $\times$ & $\checkmark$
		& $84.80 \pm 7.64$
		& $76.80 \pm 11.91$
		& $70.27 \pm 13.55$ \\
		
		Domain+LRI
		& $\checkmark$ & $\times$ & $\times$ & $\checkmark$
		& $85.84 \pm 8.54$
		& $78.80 \pm 9.69$
		& $73.33 \pm 14.45$ \\
		
		Domain+C+LRI
		& $\checkmark$ & $\checkmark$ & $\times$ & $\checkmark$
		& $86.75 \pm 8.07$
		& $79.75 \pm 10.31$
		& $77.29 \pm 16.44$ \\
		
		Full PAMI-Net
		& $\checkmark$ & $\checkmark$ & $\checkmark$ & $\checkmark$
		& $93.91 \pm 5.27$
		& $89.85 \pm 6.55$
		& $87.55 \pm 9.53$ \\
		
		\hline
	\end{tabular}
	
	\vspace{2pt}
	\parbox{\columnwidth}{
		\footnotesize
		D denotes domain-adversarial alignment; C denotes class-conditional prototype alignment (Pull and Repel); I denotes bidirectional cross-modal instance matching using paired source- and target-domain samples; L denotes low-rank cross-modal interaction.
	}
	
	\endgroup
\end{table}


\subsubsection{Effect of Target-Domain Pairing Correctness}

\begin{figure*}[!t]
	\centering
	\includegraphics[width=0.95\textwidth]{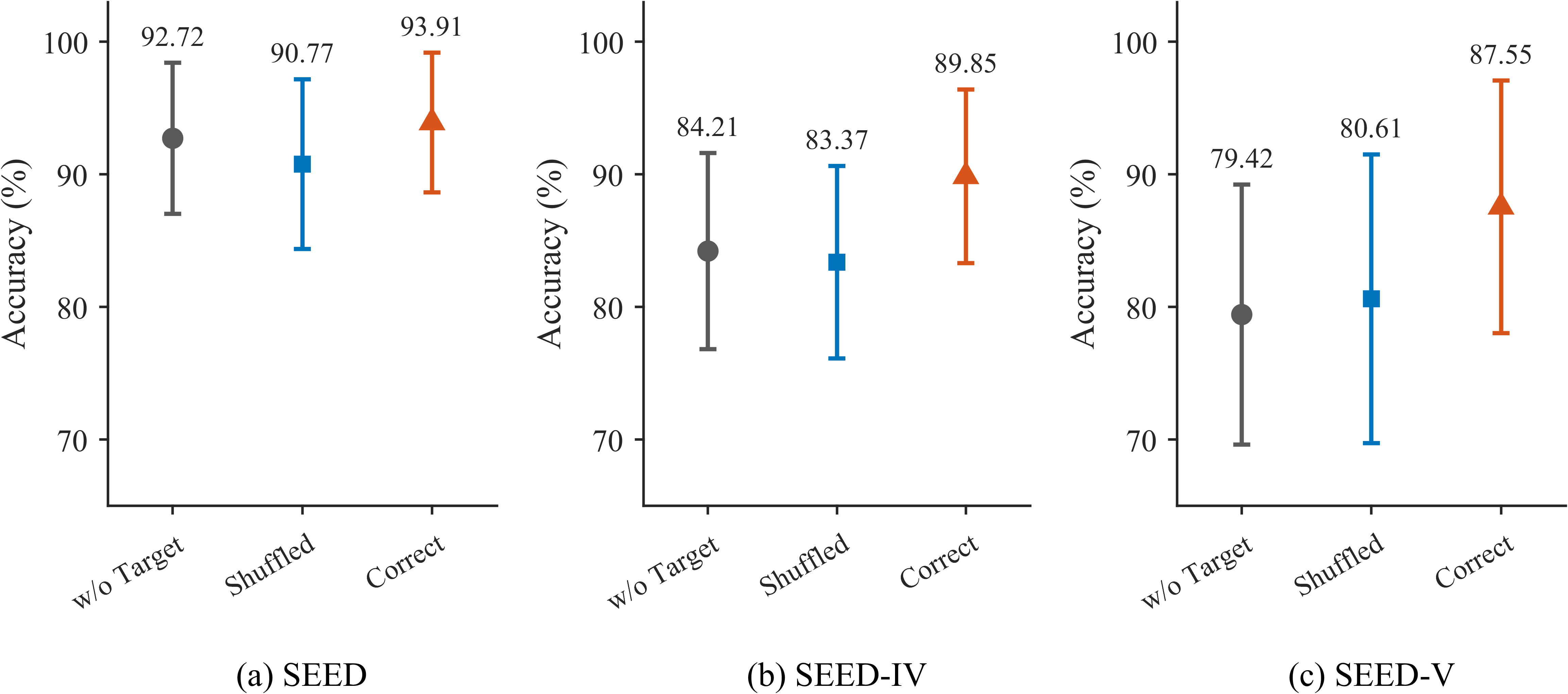}
	\caption{Effect of different target-domain matching strategies on cross-subject multimodal emotion recognition across three datasets. ``w/o Target'' removes the target-domain matching loss while retaining source-domain matching. ``Shuffled'' randomly mismatches EEG--eye-tracking pairs in the target domain while retaining the target-domain matching loss. ``Correct'' uses the true synchronized EEG--eye-tracking pairs from the target domain. Error bars indicate standard deviations.}
	\label{fig:target_matching}
\end{figure*}

To evaluate the effectiveness of synchronized pairing information in the unlabeled target domain, we compare three target-domain matching strategies, as shown in Fig.~\ref{fig:target_matching}. Across all three datasets, the model using correct target-domain pairings achieves the highest accuracy. The performance difference between w/o Target and Shuffled further indicates that the benefits of target-domain matching do not arise simply from additional training constraints, but depend on the actual instance-level correspondences between synchronized EEG--eye-tracking samples. These results highlight the importance of exploiting synchronized pairing information for cross-modal correspondence learning in the unlabeled target domain.

\subsubsection{Comparison of Fusion Strategies}

Table~\ref{tab:fusion_comparison} compares different fusion strategies by varying only the fusion mechanism. PAMI-Net with LRI achieves the highest Accuracy on all three datasets. Compared with the parameter-matched MLP, LRI maintains a performance advantage with nearly identical parameter counts and computational costs, indicating that its effectiveness stems from explicitly modeling multiplicative interactions between modalities rather than increasing model capacity.

Full bilinear fusion requires 2,196.868 K parameters and 4.3936 M FLOPs, whereas LRI uses only approximately 5.1\% of these parameters and FLOPs. Moreover, LRI reduces inference latency from 5.1127 ms to 0.2203 ms, achieving a favorable balance between recognition performance and computational efficiency.

\begin{table*}[t]
	\centering
	\caption{Comparison of fusion strategies in classification accuracy (\%) and computational complexity.}
	\label{tab:fusion_comparison}
	
	\small
	\renewcommand{\arraystretch}{1.25}
	\setlength{\tabcolsep}{5pt}
	
	\begin{tabular}{c|ccc|ccc}
		\hline
		
		\multirow{2}{*}{Fusion Strategy}
		& \multicolumn{3}{c|}{Classification Accuracy (\%)}
		& \multicolumn{3}{c}{Computational Complexity} \\
		
		\cline{2-7}
		& SEED & SEED-IV & SEED-V
		& Fusion Params (K) & FLOPs (M) & Latency (ms/batch) \\
		
		\hline
		
		Concatenation
		& $92.14 \pm 5.88$
		& $86.38 \pm 7.54$
		& $86.46 \pm 11.71$
		& 66.820 & 0.1336 & 0.1447 \\
		
		Parameter-Matched MLP
		& $92.69 \pm 6.41$
		& $89.49 \pm 7.33$
		& $86.85 \pm 13.85$
		& 112.036 & 0.2239 & 0.2382 \\
		
		Full Bilinear Fusion
		& $91.84 \pm 6.13$
		& $86.14 \pm 7.83$
		& $84.41 \pm 13.56$
		& 2196.868 & 4.3936 & 5.1127 \\
		
		PAMI-Net (LRI)
		& $93.91 \pm 5.27$
		& $89.85 \pm 6.55$
		& $87.55 \pm 9.53$
		& 112.004 & 0.2239 & 0.2203 \\
		
		\hline
	\end{tabular}
	
	\vspace{2pt}
	\begin{minipage}{\textwidth}
		\footnotesize
		Fusion-module parameters and FLOPs are reported for a four-class SEED-IV head; FLOPs denote one-sample forward computation. Forward latency is measured per batch of 64 in FP32 evaluation mode on an NVIDIA GeForce RTX 3090 using PyTorch 1.12.0 and CUDA 11.3. CUDA events are used with synchronization after 100 warm-up iterations and 300 timed repetitions. The reported latency is the mean batch latency and excludes Stage I/II and data loading.
	\end{minipage}
\end{table*}


\subsection{Mechanism Analysis and Visualization}
\label{sec:mechanism_analysis}

\begin{figure*}[!t]
	\centering
	
	 \begin{minipage}{0.95\textwidth}
		\centering
		\includegraphics[width=\linewidth]{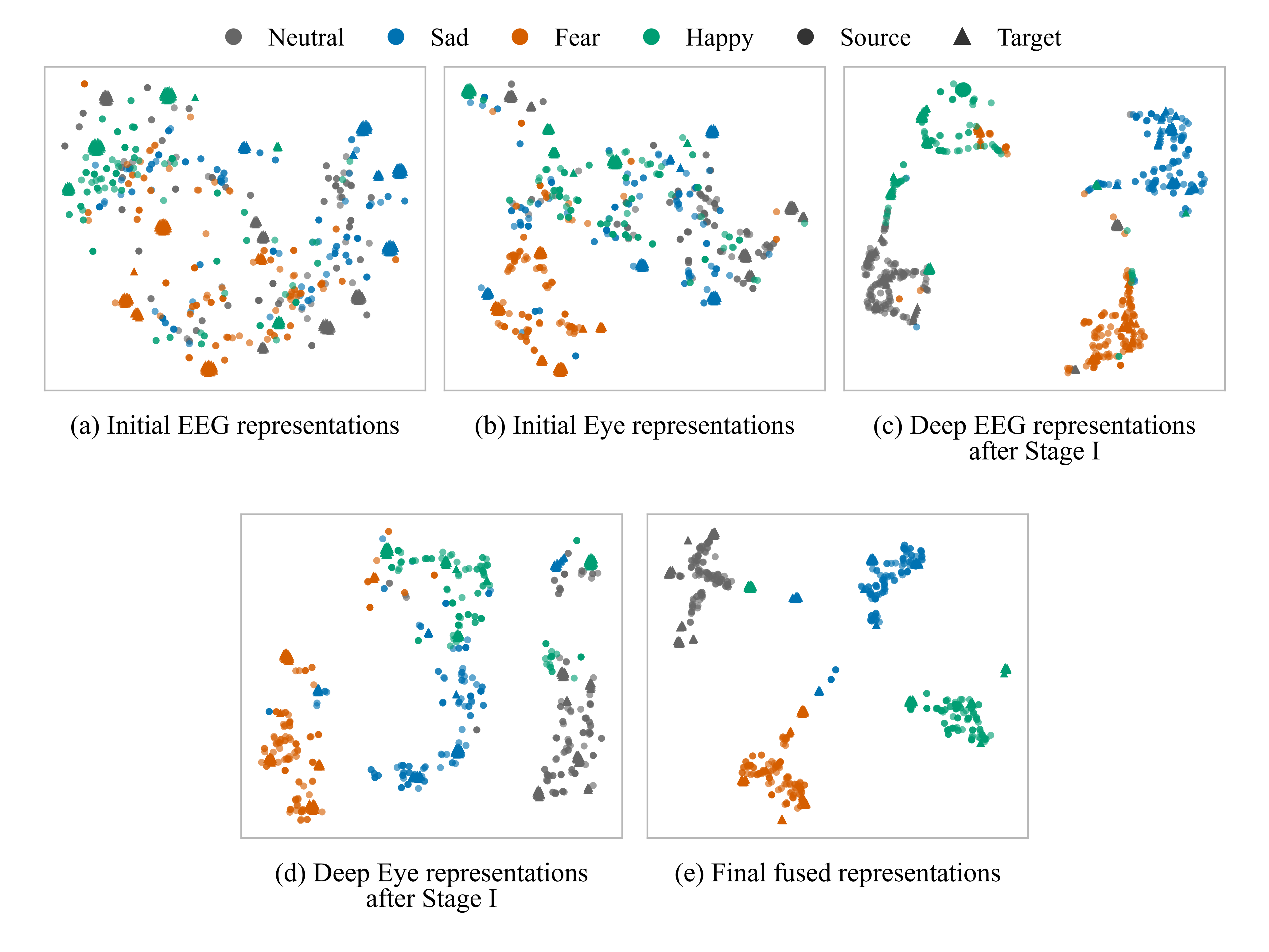}
		\caption{t-SNE visualization of EEG, eye-tracking, and fused representations at different stages of PAMI-Net on SEED-IV Session 2, with subject 1 as the target and the remaining 14 subjects as the source domain.}
		\label{fig:tsne}
	\end{minipage}

	\vspace{0.3cm}

	\begin{minipage}[t]{0.47\textwidth}
		\centering
		\includegraphics[width=\linewidth]{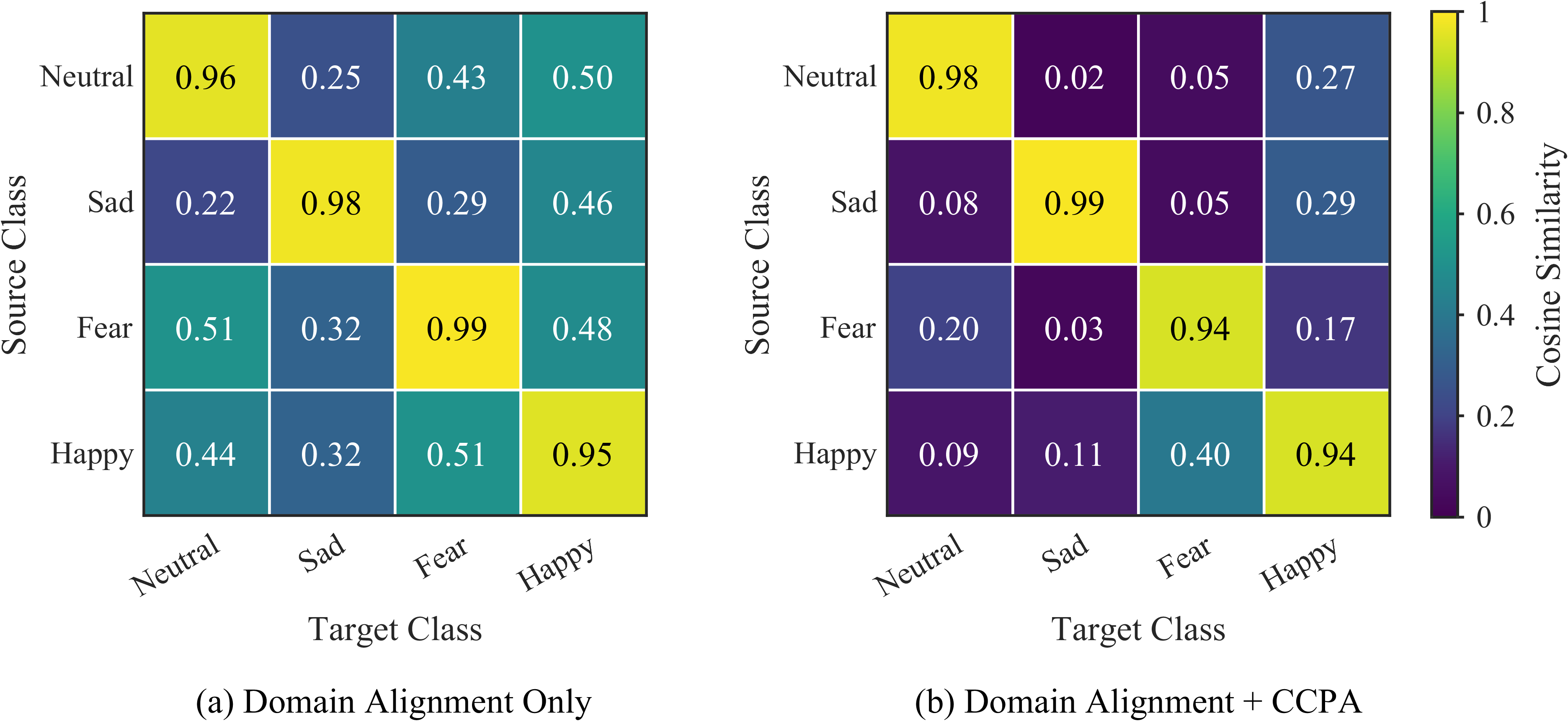}
		
		\vspace{2mm}
		\refstepcounter{figure}
		\label{fig:prototype_similarity}
		\parbox[t]{\linewidth}{
			\small
			\textbf{Figure \thefigure:}
			Class-wise prototype similarity matrices on SEED-IV, illustrating the effect of CCPA on cross-domain class alignment.
		}
	\end{minipage}
	\hfill
	\begin{minipage}[t]{0.47\textwidth}
		\centering
		\includegraphics[width=\linewidth]{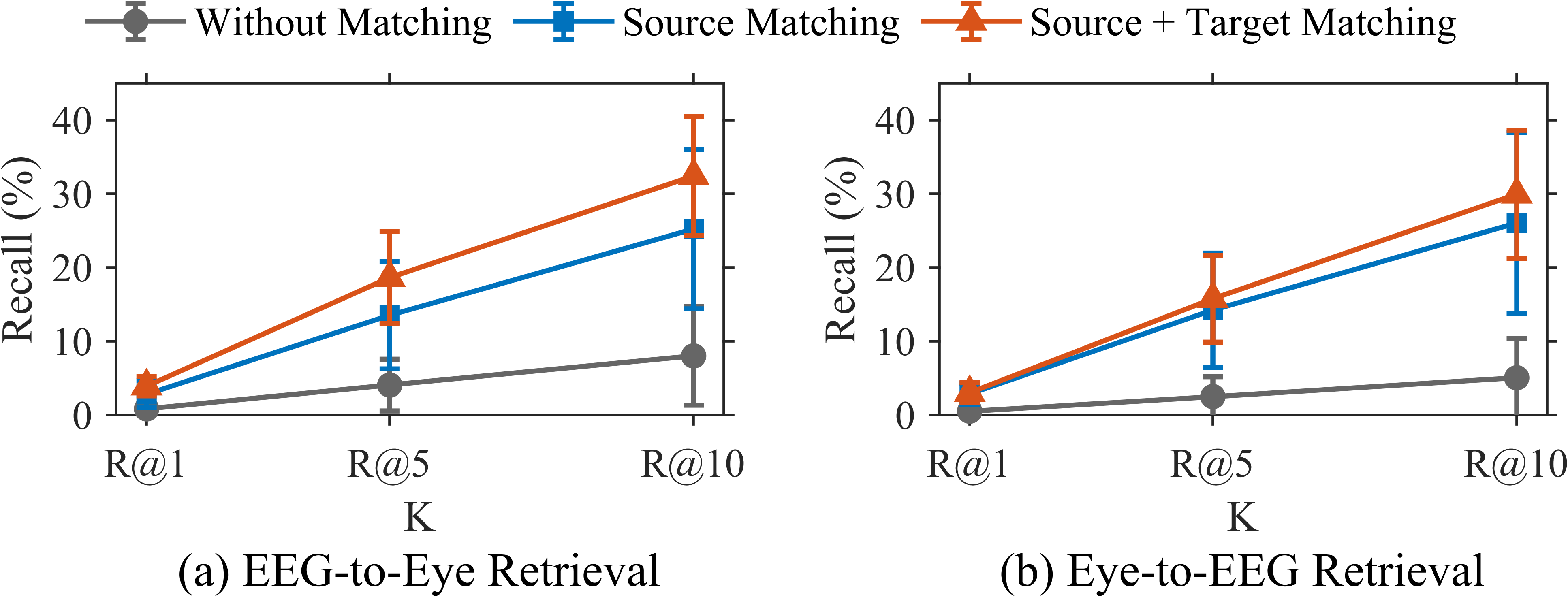}
		
		\vspace{2mm}
		\refstepcounter{figure}
		\label{fig:retrieval}
		\parbox[t]{\linewidth}{
			\small
			\textbf{Figure \thefigure:}
			Held-out bidirectional cross-modal retrieval on SEED-IV, evaluating the contribution of synchronized target-domain pairs.
		}
	\end{minipage}

\end{figure*}

Figure~\ref{fig:tsne} presents t-SNE visualizations of feature representations at different stages of PAMI-Net on the SEED-IV dataset, where colors indicate emotion categories and marker shapes distinguish the source and target domains. As shown in Fig.~\ref{fig:tsne}(a)--(b), the initial EEG and eye-tracking features exhibit substantial overlap among emotion categories, with no clear discriminative structure. After category-conditional prototype alignment in Stage I, the representations in Fig.~\ref{fig:tsne}(c)--(d) show improved category clustering in both modalities. However, local category overlap and samples deviating from the main clusters remain. In contrast, the final fused representation in Fig.~\ref{fig:tsne}(e) exhibits clearer category separation. These results indicate that category-conditional alignment improves the discriminability of unimodal representations, while instance-level correspondence learning and low-rank interaction further promote the integration of complementary emotional information from EEG and eye-tracking signals.

To further analyze the effect of class-conditional prototype alignment on cross-domain category structures, Figure~\ref{fig:prototype_similarity} presents the cosine similarities between the source-domain and target-domain prototypes of the four emotion categories. For this post-training analysis, class-wise prototypes are computed using ground-truth labels, which are not involved in model optimization or checkpoint selection. With domain-level alignment alone, same-class prototypes maintain relatively high similarity, but noticeable cross-class associations remain. After introducing CCPA, the similarity between same-class prototypes remains largely stable, while that between different-class prototypes decreases substantially. Consequently, the average similarity gap between same-class and different-class prototypes increases from 0.576 to 0.817. These results indicate that CCPA further strengthens the cross-domain category discriminative structure on top of overall domain alignment, reducing feature confusion between different emotion categories.

To evaluate the generalization of learned cross-modal correspondences, we conduct bidirectional retrieval experiments on test samples excluded from target-domain matching training. For each query sample, 128 candidate time windows from the other modality are ranked according to cosine similarity, with the corresponding time window acquired synchronously from the other modality serving as the ground-truth match. Recall@K (R@K, where K = 1, 5, and 10) measures the proportion of queries for which the correct match appears among the top K retrieved candidates. Figure~\ref{fig:retrieval} presents the retrieval results. Without matching constraints, retrieval performance is relatively low in both directions. Introducing source-domain matching improves retrieval performance, while further incorporating synchronized pairing information from the target domain leads to additional improvements in R@K in both directions. These results indicate that source-domain pairing relationships establish effective instance-level constraints for cross-modal learning, while synchronized pairing information from the unlabeled target domain further strengthens the correspondences between the two modalities. Overall, PAMI-Net learns category-discriminative emotion representations and establishes cross-modal correspondences that generalize to test samples excluded from target-domain matching training.

\section{Conclusion}
\label{sec:conclusion}

This paper proposes the PAMI-Net to address the challenges of cross-subject representation transfer and cross-modal information utilization in EEG--eye-tracking emotion recognition. The framework jointly models cross-domain category-conditional prototype alignment and instance-level cross-modal correspondences. It exploits labeled source-domain information and synchronized pairing relationships in the unlabeled target domain to learn reliable multimodal representations. Low-rank cross-modal interaction is further employed to integrate complementary information from EEG and eye-tracking signals. These findings highlight the importance of preserving category-level discriminative structures and establishing reliable cross-modal correspondences for cross-subject multimodal emotion recognition. The proposed method provides a new approach to multimodal knowledge transfer for unlabeled target subjects.

Experiments on three public datasets, SEED, SEED-IV, and SEED-V, demonstrate the effectiveness of PAMI-Net. Cross-subject evaluations show that the proposed method achieves strong recognition performance under both mixed-session and per-session protocols, indicating consistent recognition performance across multiple datasets and session conditions. Further ablation studies and mechanism analyses reveal that cross-domain category structure constraints and instance-level cross-modal matching contribute to multimodal representation learning from complementary perspectives. In particular, synchronized pairing information in the unlabeled target domain provides effective supervision for establishing instance-level correspondences between heterogeneous modalities. Comparisons of fusion strategies further show that low-rank cross-modal interaction reduces computational overhead while maintaining high recognition performance. Overall, these results highlight the importance of jointly preserving cross-domain category structures, establishing reliable cross-modal correspondences, and efficiently modeling complementary feature interactions for cross-subject multimodal emotion recognition.

Although PAMI-Net has achieved promising results on existing benchmark datasets, its evaluation has been primarily limited to EEG and eye-tracking data collected in relatively controlled settings. Future work will investigate the model's generalization capabilities in natural interactive environments, across different devices, and under varying signal quality conditions. We will also explore the joint modeling of additional physiological and behavioral modalities, as well as robust cross-modal correspondence and dynamic interaction mechanisms under missing-modality conditions. These efforts aim to extend cross-subject multimodal emotion recognition to more complex real-world application scenarios.

\section*{CRediT authorship contribution statement}

Yi Zheng: Writing -- original draft, Methodology, Software, Formal analysis, Visualization; 
Guixing Fu: Methodology, Software, Validation; 
Jiaqi Wang: Data curation, Investigation, Validation; 
Pengbo Qiao: Data curation, Investigation; 
Lingfei He: Writing -- review \& editing, Supervision; 
Jiong Zhang: Conceptualization, Methodology, Supervision; 
Junhai Xu: Conceptualization, Supervision, Funding acquisition; 
Mengting Liu: Conceptualization, Project administration, Funding acquisition.

\section*{Data availability}

The SEED, SEED-IV, and SEED-V datasets are provided by the
BCMI Laboratory, Shanghai Jiao Tong University, and are
available upon application under the provider's license
agreement (see the \href{https://bcmi.sjtu.edu.cn/ApplicationForm/apply_form/}{official application portal}).
The authors do not redistribute these datasets.

\section*{Declaration of competing interest}

The authors declare that they have no known competing financial interests or personal relationships that could have appeared to influence the work reported in this paper.

\section*{Declaration of generative AI and AI-assisted technologies in the manuscript preparation process}

During the preparation of this manuscript, the authors
used ChatGPT (OpenAI) solely to assist with language
polishing of selected portions of the text. Following
the use of this tool, the authors carefully reviewed
and revised the relevant content as necessary. All
data analyses, analytical decisions, scientific
interpretations, and conclusions were independently
conducted and formulated by the authors, who take
full responsibility for the content of the published
article.

\section*{Acknowledgements}

This work was supported by the National Natural Science Foundation of China under Grant 62671639. The funder had no role in the study design, data
collection, analysis, interpretation, manuscript
preparation, or decision to submit the work for publication.
\clearpage

\bibliographystyle{unsrtnat}

\balance
\bibliography{references}

\end{document}